\documentclass[10pt,twocolumn,letterpaper]{article}

\usepackage[pagenumbers]{cvpr} 
\usepackage{booktabs}  
\usepackage{multirow}  
\usepackage{array}     
\usepackage{tabularx}  

\usepackage{tabularx}  

\definecolor{cvprblue}{rgb}{0.21,0.49,0.74}
\usepackage[pagebackref,breaklinks,colorlinks,allcolors=cvprblue]{hyperref}

\def\confName{CVPR}
\def\confYear{2027}

\title{ComplexLU: An Evidence-Assisted Multi-Modal Dataset for Complex Land-Use Segmentation}

\author{
Guanjun Zhou$^{1}$,
Jienan Lyu$^{1}$,
Keyang Zhang$^{1}$,
Yihao Gu$^{1}$,
Junfei Gou$^{1}$\\
Yiwen Hu$^{1}$,
Miao Yang$^{2}$,
Jiyao Zhao$^{3}$,
Weihuan Zheng$^{1}$,
Runmin Dong$^{1,*}$\\[4pt]
$^{1}$Sun Yat-sen University\\
$^{2}$Tsinghua University\\
$^{3}$National Supercomputing Center in Shenzhen\\[2pt]
{\small $^{*}$Corresponding author: \texttt{dongrm3@mail.sysu.edu.cn}}
}

\begin{document}
\maketitle

\begin{abstract}
Thematic mapping of complex land-use categories is essential for regional planning and sustainable development. However, complex functional regions exhibit diverse spatial configurations and are often characterized by multiple constituent elements, making their identification and delineation challenging using global visual features alone. To facilitate the study of evidence-aware functional-region understanding, we introduce ComplexLU, a high-resolution, evidence-assisted multimodal dataset covering 12 foreground functional land-use categories. Each in-domain positive sample is annotated with a region-level semantic mask, localized key-element annotations, and a reasoning description. Based on these annotations, we establish six evaluation protocols covering visual-only segmentation, multi-task segmentation, category-conditioned semantic segmentation, referring-style segmentation, reasoning segmentation, and evidence-assisted referring segmentation. Extensive experiments reveal three key findings. First, under the limited-annotation setting, LLM-based segmentation models generally outperform the evaluated conventional visual segmentation baselines. Second, for functional-region segmentation with explicitly defined target categories, generating explicit reasoning descriptions or intermediate element-mask predictions does not consistently improve final segmentation performance under the evaluated protocols. Third, explicitly supervising local key elements further enhances LLM-based segmentation. Based on this finding, we introduce an element-assisted LLM-based segmentation approach that jointly predicts local element masks and holistic functional-region masks without requiring explicit reasoning-text supervision. This approach improves both segmentation accuracy and cross-region generalization. These findings highlight the importance of explicit local visual supervision for advancing reliable LLM-based segmentation of complex functional land-use regions. ComplexLU provides a unified benchmark for developing more accurate and generalizable vision-language models for remote-sensing thematic mapping.
\end{abstract}

\begin{figure*}[t]
\centering
\includegraphics[
width=\textwidth
]{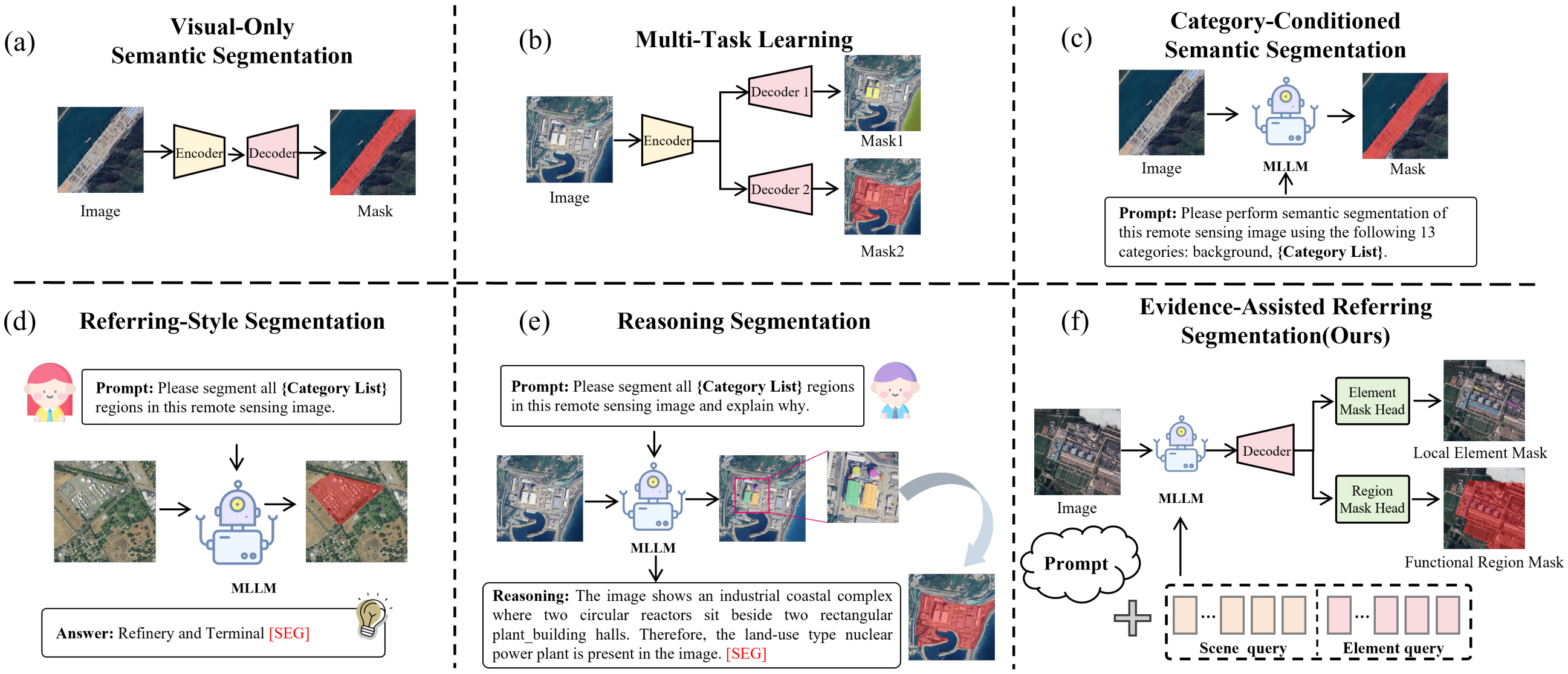}
\caption{Overview of the six evaluation protocols in ComplexLU.}
\label{fig:teaser_overview}
\end{figure*}

\section{Introduction}
Accurate thematic mapping of land-use categories from remote sensing imagery supports regional planning and spatial decision-making \cite{dong2019remote,vallet2024generating}. While some land-use types exhibit distinctive visual features and simple structural compositions, complex categories, such as large-scale industrial facilities, commercial complexes, and transportation hubs, are characterized by intricate internal compositions, extensive spatial coverage, and diverse morphological layouts. These characteristics, together with the sparse geographic distribution of specialized categories, make it difficult to infer both functional category and region boundary from image appearance alone. This creates a need for segmentation methods that associate functional-region predictions with observable visual evidence.

Existing approaches provide partial solutions but remain limited in this setting. Visual scene-classification and semantic-segmentation methods learn primarily from image appearance and region labels, but typically do not explicitly represent the functional roles or spatial relationships of constituent elements \cite{castelluccio2015land,cheng2017remote,ghosh2014survey}. Relation-aware approaches, including knowledge-graph-style representations, relational part-aware learning, and scene graphs, make structural dependencies more explicit. However, they commonly require predefined relation schemas or relatively complete annotations of constituent elements and their relationships, limiting their scalability for broad-area mapping \cite{yuan2024relational,li2025star}. Multi-source approaches further integrate points of interest, social-sensing records, or geographic metadata to support functional and semantic inference, but their effectiveness depends on the availability and consistency of such auxiliary information across regions \cite{du2020large,wang2024metasegnet}.

The continuous evolution of large language models and vision-language models presents an opportunity to advance thematic mapping beyond visual pattern matching and dependence on dense auxiliary data. By combining language understanding with visual representations, these models can potentially connect observable spatial evidence with the functional semantics required for land-use interpretation. Recent studies have explored vision-language models for geospatial referring-expression reasoning, pixel-grounded Earth-observation analysis, and urban socio-semantic segmentation \cite{zhang2026geo,shu2026terrascope,wang2026urban}. Nevertheless, these developments have not fully addressed evidence-assisted thematic mapping of standardized complex land-use categories. In this context, whether the textual expert knowledge and reasoning descriptions used by existing methods can effectively improve recognition remains an open question, as does how to leverage large language models with limited annotated samples while incorporating visual evidence localization to improve both the effectiveness and stability of mapping. A primary bottleneck hindering this exploration is the lack of suitable data infrastructure. Existing high-resolution land-use datasets do not jointly align holistic functional-region masks,  key evidence annotations, and reasoning descriptions explaining how local evidence supports thematic interpretation.

To address this gap, we introduce ComplexLU, a high-resolution, evidence-assisted multimodal dataset covering 12 foreground functional land-use categories. Each in-domain positive image is paired with a region semantic mask,  key evidence annotations, and a reasoning description. As summarized in Figure~\ref{fig:teaser_overview}, these aligned annotations support a unified benchmark comprising six evaluation protocols: visual-only segmentation, multi-task segmentation, category-conditioned semantic segmentation, referring-style segmentation, reasoning segmentation, and evidence-assisted referring segmentation.

These six protocols are designed to systematically investigate the contributions of visual representations, language-based inputs, and localized visual evidence to complex land-use segmentation. Among the conventional vision-based protocols, visual-only segmentation establishes the baselines, while multi-task segmentation examines the benefits of jointly learning local evidence and holistic region masks. The four LLM-based protocols further investigate language-guided segmentation from different perspectives. Category-conditioned semantic segmentation evaluates segmentation under category-specific textual conditions, while referring-style segmentation examines the ability of models to segment functional scenes under natural language task instructions. Reasoning segmentation further requires models to generate textual reasoning before predicting scene categories and their corresponding region masks. Finally, evidence-assisted referring segmentation additionally supervises localized evidence masks, enabling an evaluation of whether explicit local element supervision improves holistic segmentation.

Our experiments reveal several important findings. First, under the limited-annotation setting, LLM-based segmentation models generally outperform the evaluated conventional visual segmentation baselines and exhibit stronger cross-region generalization, suggesting advantages of language-guided segmentation for complex land-use understanding. Second, introducing localized visual evidence into LLM-based segmentation models further improves both segmentation accuracy and cross-region generalization, highlighting the importance of explicitly modeling the constituent visual structures of functional regions. In particular, multi-task learning achieves an in-domain mIoU improvement of 11.09 percentage points over visual-only baselines, while language-guided inputs provide an additional mIoU gain of 18.39 percentage points over conventional visual segmentation baselines. Our evidence-assisted approach surpasses the best language-guided baselines by 4.25 and 1.20 percentage points in in-domain and out-of-domain mIoU, respectively.

Furthermore, controlled experiments with oracle reasoning descriptions demonstrate the potential of accurate textual reasoning to improve segmentation, exceeding the strongest category-conditioned semantic segmentation baseline by 4.66 percentage points in in-domain mIoU. However, current reasoning segmentation models do not consistently realize this potential. Lengthy reasoning descriptions may lead to error accumulation and degrade final segmentation performance. This gap between oracle-guided and autonomous reasoning highlights the limitations of current vision-language models in generating reliable reasoning descriptions that effectively support segmentation.

Our main contributions are summarized as follows:
\begin{itemize}
    \item We introduce ComplexLU, an evidence-assisted multimodal dataset for complex land-use segmentation, providing high-resolution imagery, region semantic masks,  key evidence annotations, and reasoning descriptions.

    \item We establish a unified benchmark comprising six evaluation protocols, covering conventional visual segmentation and LLM-based semantic segmentation. Extensive experiments systematically investigate the contributions of textual semantic knowledge, localized visual evidence, and explicit reasoning to segmentation accuracy and cross-region generalization.


    \item Through controlled experiments and oracle-guided evaluation, we demonstrate the effectiveness of local element supervision and the potential of accurate textual reasoning for holistic segmentation. However, current vision-language models struggle to realize this potential through autonomous long-form reasoning. These findings provide directions for developing more reliable evidence-assisted models for remote sensing.
\end{itemize}

\section{Related Work}
\begin{table*}[t]
\raggedright
\small
\setlength{\tabcolsep}{0.4mm}
\begin{tabular}{@{}
    >{\raggedright\arraybackslash}m{3.20cm}
    >{\centering\arraybackslash}m{0.65cm}
    >{\centering\arraybackslash}m{1.80cm}
    >{\centering\arraybackslash}m{1.00cm}
    >{\centering\arraybackslash}m{1.90cm}
    >{\centering\arraybackslash}m{1.85cm}
    >{\centering\arraybackslash}m{1.25cm}
    >{\centering\arraybackslash}m{1.75cm}
    >{\centering\arraybackslash}m{1.65cm}
    >{\centering\arraybackslash}m{1.40cm}
@{}}
\toprule
\textbf{Dataset} &
\textbf{Year} &
\textbf{Image Size} &
\textbf{Count} &
\textbf{Resolution} &
\textbf{Source} &
\textbf{Classes} &
\textbf{\shortstack{Region\\Mask}} &
\textbf{\shortstack{Element\\Annotation}} &
\textbf{\shortstack{Reasoning\\Text}} \\
\midrule
WH-MAVS \cite{yuan2022wh}
& 2022
& 200$\times$200
& 47{,}137
& 1.2 m
& GEI
& 14
& $\times$
& $\times$
& $\times$ \\
METER-ML \cite{zhu2022meter}
& 2022
& 720$\times$720
& 86{,}599
& 1 m / 10 m
& Aerial + Sentinel-1/2
& 7
& $\times$
& $\times$
& $\times$ \\
ISPRS Vaihingen \cite{cramer2010dgpf}
& 2013
& 1887--3816
& 33
& 0.09 m
& Aerial
& 6
& $\checkmark$
& $\times$
& $\times$ \\
ISPRS Potsdam \cite{rottensteiner2012isprs}
& 2013
& 6000$\times$6000
& 38
& 0.05 m
& Aerial
& 6
& $\checkmark$
& $\times$
& $\times$ \\
GID \cite{tong2020land}
& 2020
& 6800--7200
& 150
& 1 m / 4 m
& GF-2
& 5 / 15
& $\checkmark$
& $\times$
& $\times$ \\
LoveDA \cite{wang2021loveda}
& 2021
& 1024$\times$1024
& 5{,}987
& 0.3 m
& GEI
& 7
& $\checkmark$
& $\times$
& $\times$ \\
FLAIR \cite{garioud2023flair}
& 2023
& 512 / 40
& 77{,}762
& 0.2 m / 10 m
& Aerial + Sentinel-2
& 19
& $\checkmark$
& $\times$
& $\times$ \\
FUSU \cite{yuan2024fusu}
& 2024
& 512 / 128
& 62{,}752
& 0.2--0.5 m
& GEI + Sentinel-1/2
& 17
& $\checkmark$
& $\times$
& $\times$ \\
STAR \cite{li2025star}
& 2025
& 512--31096
& 1{,}273
& 0.15--1.0 m
& GEI
& 11
& $\times$
& $\checkmark$
& $\times$ \\
\midrule
\textbf{ComplexLU (ours)}
& \textbf{2026}
& \textbf{428--2573}
& \textbf{5{,}220}
& \textbf{0.6--1.2 m}
& \textbf{GEI + Aerial}
& \textbf{13}
& $\checkmark$
& $\checkmark$
& $\checkmark$ \\
\bottomrule
\end{tabular}
\caption{Comparison of representative high-resolution remote-sensing datasets for thematic mapping. For ComplexLU, the 13 classes comprise 12 foreground functional land-use categories and one background category.}
\label{tab:landuse_datasets}
\end{table*}

\begin{figure*}[t]
    \centering
    \includegraphics[width=\textwidth]{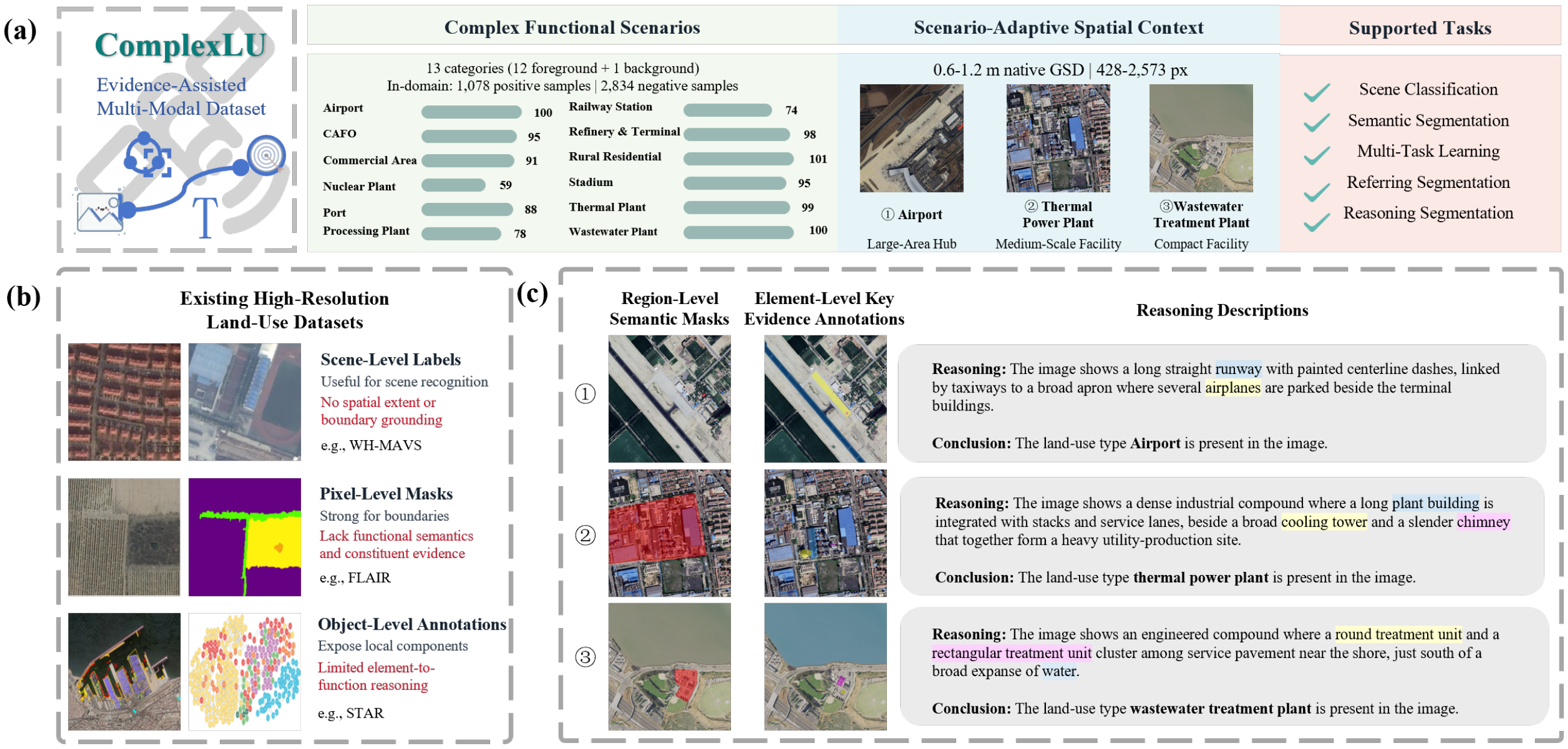}
    \caption{Overview of ComplexLU. (a) Dataset characteristics, including statistics for the 12 in-domain foreground categories, diverse spatial contexts, and supported tasks. (b) Limitations of existing high-resolution land-use datasets. (c) ComplexLU provides aligned region masks,  key-evidence annotations, and reasoning descriptions, linking localized evidence to holistic functional-region interpretation.}
    \label{fig:dataset_comparison}
\end{figure*}

\noindent\textbf{High-Resolution Land-Use Datasets.}
Existing high-resolution remote-sensing datasets provide supervision at different semantic and spatial levels. ISPRS Vaihingen and Potsdam~\cite{cramer2010dgpf,rottensteiner2012isprs}, GID~\cite{tong2020land}, LoveDA~\cite{wang2021loveda}, and FLAIR~\cite{garioud2023flair} primarily support pixel-level land-cover segmentation. WH-MAVS~\cite{yuan2022wh} and METER-ML~\cite{zhu2022meter} focus on image-level scene understanding, whereas FUSU~\cite{yuan2024fusu} incorporates functional semantics and temporal changes. STAR~\cite{li2025star} further provides object annotations and scene graphs for structural scene understanding. These datasets offer valuable supervision for recognizing land-cover patterns, scenes, objects, or spatial relations. However, they do not jointly associate holistic functional-region masks with localized visual evidence and textual explanations of how constituent elements support functional interpretation. As summarized in Table~\ref{tab:landuse_datasets} and Figure~\ref{fig:dataset_comparison}, ComplexLU addresses this gap by aligning region-level semantic masks, key evidence annotations, and evidence-grounded reasoning descriptions for complex functional land-use categories.

\noindent\textbf{Semantic Segmentation and Multi-Task Learning.}
Semantic segmentation has advanced substantially through CNNs, Transformers, and state-space architectures, enabling improved multiscale representation learning and long-range spatial modeling~\cite{chen2017rethinking,zhao2017pyramid,xie2021segformer,cheng2022masked,ma2024rs}. Nevertheless, complex functional regions remain challenging to distinguish due to substantial intra-class variation and similar visual compositions across categories. Multi-task architectures, such as YOLOP~\cite{wu2022yolop} and YOLOPv3~\cite{zhan2024multi}, jointly learn multiple dense perception tasks through shared representations, while relational part-aware and scene-graph methods explicitly model constituent structures and their relationships~\cite{yuan2024relational,li2025star}. Despite these advances, effectively connecting localized structural evidence with the semantic interpretation and holistic boundaries of functional regions remains an open challenge. ComplexLU provides aligned region masks and element annotations to investigate the contribution of explicit local evidence supervision to functional-region segmentation.

\noindent\textbf{Vision-Language Segmentation and Grounded Reasoning.}
Vision-language models have extended semantic segmentation by incorporating textual information into pixel-level prediction. Existing approaches explore different forms of
language-guided segmentation, including category-conditioned segmentation, instruction-guided segmentation, and referring expression segmentation. PSALM~\cite{zhang2024psalm}, GSVA~\cite{xia2024gsva}, and InstructSeg~\cite{wei2025instructseg} explore category-conditioned or instruction-driven segmentation, while PixelLM~\cite{ren2024pixellm}, OMG-LLaVA~\cite{zhang2024omg}, and LIRA~\cite{li2025lira} investigate the integration of language generation, visual grounding, and mask prediction. M$^2$SA~\cite{jangmmr} further extends reasoning segmentation to multi-target and multi-granularity settings through early local feature fusion and multiple segmentation tokens. In remote sensing, MetaSegNet~\cite{wang2024metasegnet}, SegEarth-OV3~\cite{li2025segearth}, and SegEarth-R2~\cite{Xin_2026_CVPR} extend language-guided segmentation to geospatial imagery, open-vocabulary recognition, and diverse target granularities. Recent studies further explore spatial reasoning and visual grounding in geospatial applications~\cite{zhang2026geo,wang2026urban,shu2026terrascope}.

Despite these advances, the ability of vision-language models to connect intermediate visual evidence with holistic functional-region predictions remains insufficiently explored. In particular, it is unclear whether explicitly incorporating localized evidence into language-guided segmentation can improve both segmentation accuracy and cross-region generalization, and whether autonomous textual reasoning can reliably translate local observations into accurate region-level predictions. ComplexLU provides an aligned dataset and a unified benchmark comprising category-conditioned, referring-style, reasoning, and evidence-assisted referring segmentation protocols to systematically investigate these questions.

\section{Dataset}

\begin{figure*}[t]
    \centering
    \includegraphics[width=0.8\textwidth]{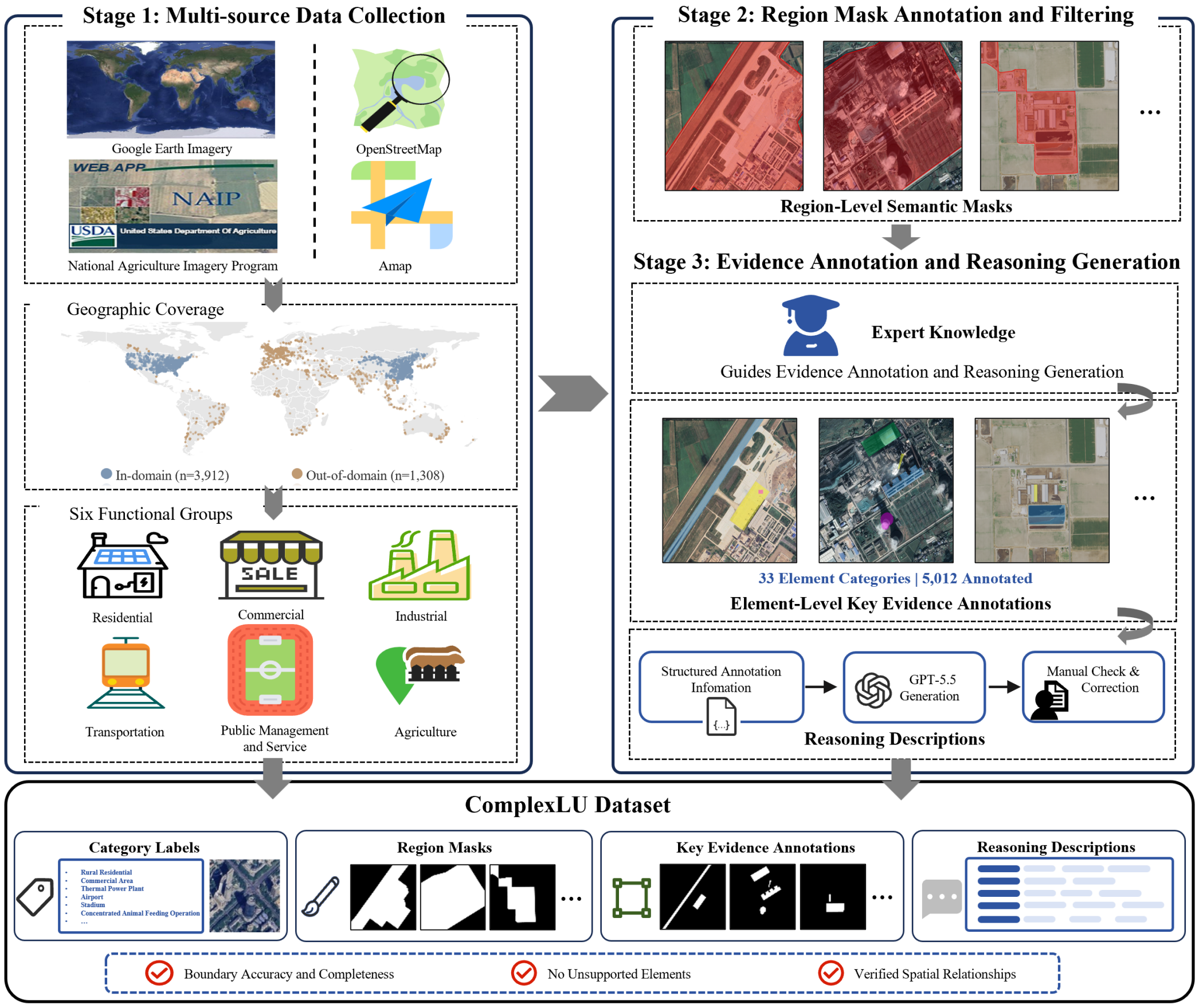}
    \caption{Overview of the ComplexLU construction pipeline, including multi-source data collection, region annotation, evidence-grounded annotation, and quality control.}
    \label{fig:complexlu_pipeline}
\end{figure*}

We introduce ComplexLU, an evidence-assisted multimodal dataset for complex land-use understanding in high-resolution remote sensing imagery. The dataset comprises high-resolution imagery with native ground sampling distances (GSDs) ranging from approximately 0.6 m to 1.2 m. All images are resized to $1024 \times 1024$ pixels for standardized model input. The construction pipeline is illustrated in Figure~\ref{fig:complexlu_pipeline}.

\subsection{Data Generation and Annotation}
\label{sec:data-generation}

We develop a multi-stage pipeline to construct ComplexLU, transforming multi-source remote sensing imagery and geographic information into region masks, localized key visual evidence, and textual reasoning descriptions.

\paragraph{Stage 1: Multi-source Data Collection.}

We collect high-resolution remote sensing imagery from Google Earth and the NAIP imagery distributed in METER-ML~\cite{zhu2022meter}. Geographic information, including target locations, functional land-use categories, and region polygons, is obtained from OpenStreetMap (OSM) and Amap. The in-domain samples are collected from China and the United States, whereas the out-of-domain samples are collected from other geographic regions worldwide.

Positive samples are constructed through two complementary approaches in the in-domain set. For target categories represented in METER-ML, we first identify candidate images and locations from the dataset, and then use OSM to verify their functional land-use categories and obtain initial region polygons. For categories not covered by METER-ML, we query OSM for relevant geographic entities, retrieve their locations and polygons, and acquire the corresponding imagery from Google Earth. All positive samples in the out-of-domain set are acquired from Google Earth.

Some negative samples are drawn from non-target scenes in METER-ML, while others are obtained from Google Earth imagery acquired at non-target locations identified through OSM and Amap. We deliberately select hard negatives containing visual structures that may be confused with the target categories. For example, highways with elongated transportation corridors may resemble large-scale transportation facilities and induce false-positive predictions. Further details on data acquisition and source-specific sample distributions are provided in the supplementary material.

\paragraph{Stage 2: Region Mask Annotation and Filtering.}

OSM polygons serve as initial region annotations and are manually refined according to the visible content of the corresponding imagery. Samples with unreliable boundaries, incomplete target regions, severe mixed land use, or ambiguous dominant functions are discarded. Negative samples are also manually inspected to ensure that none of the 12 foreground categories is present. This process produces region semantic masks for positive samples in both subsets.

\paragraph{Stage 3: Evidence Annotation and Reasoning Generation.}

We first establish sample-agnostic expert knowledge for the 12 foreground categories, defining their essential visual elements and category-to-element correspondences. This knowledge guides the identification of key visual evidence and the construction of evidence-grounded annotations.

\textbf{Key Evidence Annotation.}
Guided by the expert knowledge, annotators use X-AnyLabeling~\cite{xanylabeling2023} to delineate key evidence elements in in-domain imagery using polygons. Rather than exhaustively annotating all instances, we retain only elements that directly support functional land-use interpretation. These annotations establish spatial correspondences between local visual evidence and region functional categories.

\textbf{Reasoning Description Generation.}
For each in-domain positive sample, we condition GPT-5.5~\cite{openai2026gpt55} on the remote sensing image, land-use category, and structured evidence annotations, including the categories and locations of key elements. The generation prompt instructs GPT-5.5 to identify relevant visual evidence, describe spatial relationships, and explain how these observations support the target land-use function. The resulting descriptions connect localized visual evidence with textual reasoning and holistic functional-region interpretation.

\paragraph{Stage 4: Annotation Quality Control.}

We manually verify all annotations against the original imagery and corresponding semantic information. Region masks are checked for boundary accuracy and target-region completeness, while evidence annotations are examined for their correspondence to meaningful visual structures. Reasoning descriptions are reviewed for evidence validity, spatial consistency, and functional correctness. Descriptions containing unsupported evidence, inaccurate spatial relationships, or inconsistent interpretations are removed to ensure annotation reliability.

\subsection{Dataset Statistics}
\label{sec:dataset-statistics}

ComplexLU contains 5,220 images, comprising 3,912 in-domain images (1,078 positive and 2,834 negative samples) and 1,308 out-of-domain images (902 positive and 406 negative samples). The 12 foreground categories represent six major functional land-use domains, covering diverse human activities and built environments. Their varying spatial configurations and constituent elements provide a challenging testbed for fine-grained functional land-use understanding.

The annotation coverage differs between the two subsets. Each in-domain positive sample is annotated with a region semantic mask, key evidence annotations, and a reasoning description. In total, the in-domain set contains 5,012 element annotations across 33 evidence-element categories. Out-of-domain positive samples are annotated only with region semantic masks, enabling the evaluation of cross-region semantic segmentation generalization.

Detailed category-wise sample counts, evidence-element statistics, and additional dataset characteristics are provided in the supplementary material.

\section{Experiments}
\subsection{Evidence-Assisted Referring Segmentation}
\label{sec:evidence_assisted}

We develop an evidence-assisted segmentation framework based on SegEarth-R2~\cite{Xin_2026_CVPR} to investigate the role of local element supervision in LLM-based functional land-use segmentation. The framework adopts a decoupled dual-branch architecture, retaining the Swin-B backbone and Mask2Former decoder for pixel-level segmentation, while employing Mipha-3B~\cite{10.1609/aaai.v39i10.33194} to extract multimodal representations from the input image and prompt. The two branches independently encode the shared image, with multimodal representations serving as content queries for the segmentation decoder.

Specifically, we divide the 100 learnable queries into two groups: 50 scene-level queries for predicting 13-class functional-region masks and 50 element-level queries for multi-class element segmentation. Each group is independently matched to its corresponding annotations using Hungarian matching, and both objectives are jointly optimized. Without requiring reasoning-text generation or language-generation supervision, the framework directly learns local visual structures and holistic functional regions through mask supervision. Further architectural and implementation details are provided in the supplementary material.

\subsection{Experimental Setup and Metrics}

We split the in-domain set into training and test subsets
at a 7:3 ratio (2,738 and 1,174 images), using stratified
random sampling by land-use category to maintain similar
class distributions across the two subsets. The out-of-domain
set is reserved exclusively for cross-domain evaluation.

We organize the benchmark into six input--output protocols:
visual-only segmentation, multi-task segmentation,
category-conditioned semantic segmentation, referring-style
segmentation, reasoning segmentation, and evidence-assisted referring segmentation. Visual-only segmentation receives
only an image and outputs a dense land-use map. Multi-task
segmentation jointly predicts functional-region masks and
key-evidence masks. Category-conditioned semantic segmentation
takes candidate category names as conditions, predicts
the presence and mask of each candidate category, and
composes them into a 13-class semantic map. Referring-style
segmentation receives an image and a textual task instruction,
and predicts the scene categories and their corresponding
region masks. Reasoning segmentation first generates a
free-form reasoning description and then predicts the
functional categories and their region masks. Evidence-assisted referring segmentation is our proposed approach, which jointly predicts local key-element masks and holistic functional-region masks under a referring-style instruction. It explicitly supervises local visual evidence without requiring reasoning-text generation, enabling us to investigate its contribution to segmentation accuracy and cross-region generalization. In addition, we examine evidence-grounded reasoning, which jointly supervises reasoning descriptions and local element-mask predictions during training and allows models to autonomously generate intermediate reasoning and evidence predictions at inference. The potential of accurately grounded reasoning is further investigated through oracle-guided experiments, as discussed in Section~\ref{sec:oracle-guided}.

All models are evaluated on the same test sets, ensuring a fair comparison across methods.
 All images and annotations are resized to
$1024\times1024$, and all methods use RGB inputs.
Models are trained with an effective global batch size of 8
on a computing platform equipped with NVIDIA RTX 4090
GPUs. Method-specific optimization
settings follow the corresponding official implementations.

For a unified comparison, the final output of every method
is converted into a 13-class semantic map containing
12 foreground land-use categories and background.
We report mean Intersection over Union (mIoU), mean
Accuracy (mAcc), and Overall Accuracy (OA) separately
on the in-domain and out-of-domain test sets. mIoU is
the primary metric because it weights categories equally
and captures both the spatial coverage of functional regions
and false-positive delineation; mAcc provides a
complementary class-balanced measure, and OA reflects
global pixel accuracy.

Both the in-domain and out-of-domain test sets contain
negative samples in which none of the target land-use
categories is present. For these samples, a correct
prediction requires rejecting all candidate targets and
producing an all-background semantic map. False-positive
foreground predictions are penalized through the same
unified 13-class evaluation.

We evaluate Mask2Former \cite{cheng2022masked},
VMamba \cite{liu2024vmamba}, and DeepLabV3
\cite{chen2017rethinking} as visual-only segmentation
baselines, and YOLOP \cite{wu2022yolop} and YOLOPv3
\cite{zhan2024multi} for multi-task segmentation.
PSALM \cite{zhang2024psalm} and GSVA
\cite{xia2024gsva} are evaluated using their semantic
segmentation implementations for category-conditioned
segmentation. PixelLM~\cite{ren2024pixellm},
M$^2$SA~\cite{jangmmr}, and SegEarth-R2~\cite{Xin_2026_CVPR}
are evaluated under the referring-style and reasoning
segmentation protocols. These models support
language-guided mask prediction, enabling comparisons
of different language-guided segmentation paradigms.
Prompt and answer templates, foreground-only metrics,
precision and recall of negative rejection, and
category-wise performance are provided in the
supplementary material.

\subsection{Quantitative Results}

\begin{table}[t]
\centering
\small
\setlength{\tabcolsep}{3.5pt}
\renewcommand{\arraystretch}{1.05}

\caption{Overall comparison of conventional and LLM-based semantic
segmentation methods on the in-domain and out-of-domain test sets of
ComplexLU. Higher is better for all metrics. \textbf{Bold} marks the best
result and \underline{underline} the second-best result in each column.
``w/ evidence'' is the full element-assisted model, and ``w/o evidence'' the
scene-only variant trained without element supervision.}
\label{tab:overall_task_comparison}

\begin{tabular}{@{}lcccccc@{}}
\toprule
& \multicolumn{3}{c}{In-domain} & \multicolumn{3}{c}{Out-of-domain} \\
\cmidrule(lr){2-4} \cmidrule(lr){5-7}
Method & mIoU & mAcc & OA & mIoU & mAcc & OA \\
\midrule

\multicolumn{7}{@{}l}{\textit{Visual-Only Segmentation}} \\
Mask2Former & 42.35 & 52.53 & 79.11 & 29.17 & 39.26 & 65.34 \\
VMamba      & 38.15 & 48.88 & 70.79 & 25.43 & 35.41 & 56.18 \\
DeepLabV3   & 39.61 & 51.28 & 75.62 & 27.26 & 37.65 & 60.73 \\

\addlinespace[1.5pt]
\multicolumn{7}{@{}l}{\textit{Multi-Task Segmentation}} \\
YOLOP       & 50.12 & 60.49 & 86.22 & 35.64 & 46.38 & 71.06 \\
YOLOPv3     & 53.44 & 65.32 & 87.87 & 38.72 & 51.27 & 73.51 \\

\midrule

\multicolumn{7}{@{}l}{\textit{Category-Conditioned Segmentation}} \\
PSALM       & \underline{71.83} & 82.50 & \underline{97.34} & 40.13 & 48.83 & 83.24 \\
GSVA        & 64.21 & 74.29 & 96.55 & 42.19 & 48.69 & 83.79 \\

\addlinespace[1.5pt]
\multicolumn{7}{@{}l}{\textit{Referring-Style Segmentation}} \\
PixelLM     & 70.68 & 80.41 & 97.10 & 51.07 & 58.71 & \underline{86.54} \\
M$^2$SA       & 67.96 & 82.42 & 96.56 & 48.23 & 60.10 & 84.06 \\
SegEarth-R2 & 69.63 & 82.59 & 96.88 & \underline{52.55} & \textbf{65.75} & 85.71 \\

\addlinespace[1.5pt]
\multicolumn{7}{@{}l}{\textit{Reasoning Segmentation}} \\
PixelLM     & 68.66 & 81.33 & 96.76 & 47.62 & 57.26 & 85.47 \\
M$^2$SA       & 66.16 & 77.66 & 96.52 & 45.34 & 56.47 & 83.81 \\
SegEarth-R2 & 61.25 & 72.87 & 96.40 & 44.07 & 56.63 & 82.33 \\

\midrule
\textbf{Ours} w/o evidence & 71.06 & \underline{83.26} & 97.19 & 39.17 & 49.57 & 82.12 \\
\textbf{Ours} w/ evidence  & \textbf{76.08} & \textbf{86.19} & \textbf{97.60}
                          & \textbf{53.75} & \underline{63.04} & \textbf{86.78} \\

\bottomrule
\end{tabular}
\end{table}

We evaluate the six benchmark protocols on both in-domain and out-of-domain test sets. Our experiments reveal three major findings.

As shown in Table~\ref{tab:overall_task_comparison}, LLM-based segmentation models generally outperform conventional visual segmentation methods in both segmentation accuracy and cross-region generalization. Their pretrained semantic representations provide more transferable knowledge for recognizing complex functional land-use categories with diverse visual appearances, particularly under limited task-specific supervision.

We further find that explicit textual reasoning does not consistently improve segmentation performance. Reasoning-based approaches do not always outperform direct referring-style segmentation, as errors in intermediate semantic interpretation and spatial reasoning may propagate to final region predictions. This indicates that generating detailed reasoning descriptions does not necessarily lead to more accurate spatial predictions.

Finally, our proposed evidence-assisted referring segmentation framework further improves LLM-based segmentation through explicit local element supervision. By jointly predicting key-element masks and holistic functional-region masks, our method learns to associate discriminative local structures with functional-region semantics without requiring reasoning-text generation. The improvements in both in-domain segmentation and out-of-domain generalization demonstrate the effectiveness of localized visual supervision for enhancing LLM-based functional land-use segmentation.

\begin{table}[t]
\centering
\small
\setlength{\tabcolsep}{4.0pt}
\renewcommand{\arraystretch}{1.05}

\caption{Comparison of referring-style (baseline), evidence-grounded, and oracle-guided reasoning segmentation on ComplexLU. Oracle guidance uses human-verified descriptions and is evaluated on the in-domain test set only.}

\label{tab:oracle_comparison}
\vspace{-5pt}
\begin{tabular}{@{}lcccccc@{}}
\toprule
& \multicolumn{3}{c}{In-domain} & \multicolumn{3}{c}{Out-of-domain} \\
\cmidrule(lr){2-4} \cmidrule(lr){5-7}
Method & mIoU & mAcc & OA & mIoU & mAcc & OA \\
\midrule

\multicolumn{7}{@{}l}{\textit{Baseline}} \\
PixelLM     & 70.68 & 80.41 & 97.10 & 51.07 & 58.71 & 86.54 \\
SegEarth-R2 & 69.63 & 82.59 & 96.88 & 52.55 & 65.75 & 85.71 \\

\addlinespace[1.5pt]
\multicolumn{7}{@{}l}{\textit{Evidence-Grounded Segmentation}} \\
PixelLM     & 69.38 & 81.53 & 96.90 & 47.98 & 59.09 & 85.21 \\
SegEarth-R2 & 52.67 & 61.90 & 95.62 & 38.97 & 48.87 & 81.30 \\

\addlinespace[1.5pt]
\multicolumn{7}{@{}l}{\textit{Oracle-Guided Segmentation}} \\
PixelLM     & 74.11 & 86.34 & 97.24 & -- & -- & -- \\
SegEarth-R2 & 76.49 & 87.50 & 97.67 & -- & -- & -- \\

\bottomrule
\end{tabular}
\vspace{-15pt}
\end{table}

\section{Discussion}
\subsection{Oracle-Guided Segmentation}
\label{sec:oracle-guided}

To investigate the potential of accurately grounded reasoning, we evaluate the trained evidence-grounded segmentation models under oracle guidance. Specifically, annotated reasoning prefixes are provided during inference for positive samples, while autonomous predictions are retained for negative samples.

As reported in Table~\ref{tab:oracle_comparison}, oracle guidance substantially improves segmentation performance, demonstrating the potential of accurate textual reasoning for functional-region segmentation. However, the gap between oracle-guided and autonomous reasoning highlights the remaining challenges in leveraging textual reasoning and local visual grounding to improve holistic segmentation.



\subsection{Data Efficiency and Generalization under Limited Supervision}

Complex functional land-use categories are often difficult to annotate at scale due to their geographic sparsity and complex internal structures. Our results suggest that pretrained LLM-based segmentation models can achieve competitive performance under limited task-specific supervision, benefiting from semantic representations acquired during large-scale pretraining. This provides an alternative to conventional vision-based segmentation, which relies more heavily on task-specific visual supervision.

Furthermore, our experiments demonstrate that explicitly supervising local visual elements further improves the segmentation performance and cross-region generalization of LLM-based models. These findings suggest that combining transferable semantic representations with localized structural supervision is a promising direction for improving data efficiency in complex land-use understanding. Additional 10-shot experiments in the supplementary material provide further insights into the behavior of different model families under more restrictive annotation conditions.

\section{Conclusion}

In this work, we introduce ComplexLU, an evidence-assisted multimodal benchmark for complex functional land-use segmentation, together with six evaluation protocols for investigating the roles of visual representations, language-based semantic knowledge, and localized visual evidence. Extensive experiments show that LLM-based segmentation models generally outperform conventional visual methods, particularly in cross-region generalization under limited supervision. While autonomous reasoning does not consistently improve segmentation performance, our proposed evidence-assisted referring segmentation framework demonstrates that explicit local element supervision can further enhance segmentation accuracy and generalization without reasoning-text generation. Moreover, oracle-guided experiments reveal the potential of reliable evidence-grounded reasoning and the remaining challenges in autonomous evidence identification and reasoning. We hope ComplexLU will facilitate the development of more accurate and generalizable vision-language models for complex functional land-use mapping.

\clearpage

{
    \small
    \bibliographystyle{ieeenat_fullname}
    \bibliography{main}
}

\clearpage
\setcounter{page}{1}
\maketitlesupplementary

\section{Additional Dataset Details}
\label{sec:appendix_dataset_details}

\subsection{Data Collection and Land-Use Statistics}
\label{sec:appendix_naip}

ComplexLU contains 5,220 remote-sensing images from Google
Earth and the NAIP component of METER-ML~\cite{zhu2022meter}.
NAIP provides $720\times720$ image patches at approximately
$1\,\mathrm{m}$ resolution, which are resampled to
$1024\times1024$ for unified model input. The source-specific
distribution is summarized in
Table~\ref{tab:source_distribution}. 

OpenStreetMap (OSM) and Amap provide geographic references
and initial region polygons, which are manually verified and
refined. All region annotations follow the ComplexLU
taxonomy, while evidence and reasoning annotations are
provided for in-domain positive samples. The 12 foreground
categories represent six major functional land-use domains
(Table~\ref{tab:landuse_category}). The in-domain set contains
3,912 images, including 2,738 training and 1,174 test images,
and the remaining 1,308 images form the out-of-domain test
set. Table~\ref{tab:category_statistics} reports the
category-wise statistics.

\begin{table}[t]
\centering
\small
\begin{tabular}{@{}lrrr@{}}
\toprule
\textbf{Image Source} & \textbf{Train} & \textbf{ID Test} & \textbf{OOD Test} \\
\midrule
Google Earth     & 1,562 & 648   & 1,308 \\
NAIP (METER-ML)  & 1,176 & 526   & 0     \\
\midrule
\textbf{Total}   & \textbf{2,738} & \textbf{1,174} & \textbf{1,308} \\
\bottomrule
\end{tabular}
\caption{Source-specific image distribution across the
training, in-domain test (ID Test), and out-of-domain test (OOD Test) sets.}
\label{tab:source_distribution}
\end{table}

\begin{table}[t]
\centering
\small
\begin{tabularx}{\columnwidth}{@{}>{\raggedright\arraybackslash}p{0.4\columnwidth}X@{}}
\toprule
\textbf{Level I} & \textbf{Level II} \\
\midrule
01 Residential & 01 Rural Residential \\
02 Commercial & 02 Commercial Area \\
03 Industrial & 03 Processing Plant \\
& 04 Refinery and Terminal \\
& 05 Nuclear Power Plant \\
& 06 Thermal Power Plant \\
& 07 Wastewater Treatment Plant \\
04 Transportation & 08 Airport \\
& 09 Port \\
& 10 Railway Station \\
05 Public Management and Service & 11 Stadium \\
06 Agriculture & 12 Concentrated Animal Feeding Operation \\
\bottomrule
\end{tabularx}

\caption{Hierarchy of the 12 foreground land-use categories across six major functional land-use domains.}
\label{tab:landuse_category}
\end{table}

\begin{table}[t]
\centering
\small
\begin{tabularx}{\columnwidth}{@{}>{\raggedright\arraybackslash}Xrrr@{}}
\toprule
\textbf{Category} &
\textbf{Train} &
\textbf{ID Test} &
\textbf{OOD Test} \\
\midrule
Airport & 70 & 30 & 87 \\
Concentrated Animal Feeding Operation & 67 & 28 & 84 \\
Commercial Area & 63 & 28 & 33 \\
Nuclear Power Plant & 41 & 18 & 59 \\
Port & 62 & 26 & 75 \\
Processing Plant & 54 & 24 & 88 \\
Railway Station & 52 & 22 & 38 \\
Refinery and Terminal & 68 & 30 & 88 \\
Rural Residential & 71 & 30 & 74 \\
Stadium & 67 & 28 & 91 \\
Thermal Power Plant & 69 & 30 & 77 \\
Wastewater Treatment Plant & 70 & 30 & 108 \\
\midrule
Positive total & 754 & 324 & 902 \\
Negative total & 1,984 & 850 & 406 \\
\midrule
\textbf{Total} &
\textbf{2,738} &
\textbf{1,174} &
\textbf{1,308} \\
\bottomrule
\end{tabularx}

\caption{Category-wise image counts in the training, in-domain test (ID Test), and out-of-domain test (OOD Test) sets.}
\label{tab:category_statistics}
\end{table}

\subsection{Diagnostic Element Annotations}
\label{sec:appendix_diagnostic_elements}

\begin{figure}[t]
\centering
\includegraphics[width=\columnwidth,keepaspectratio]{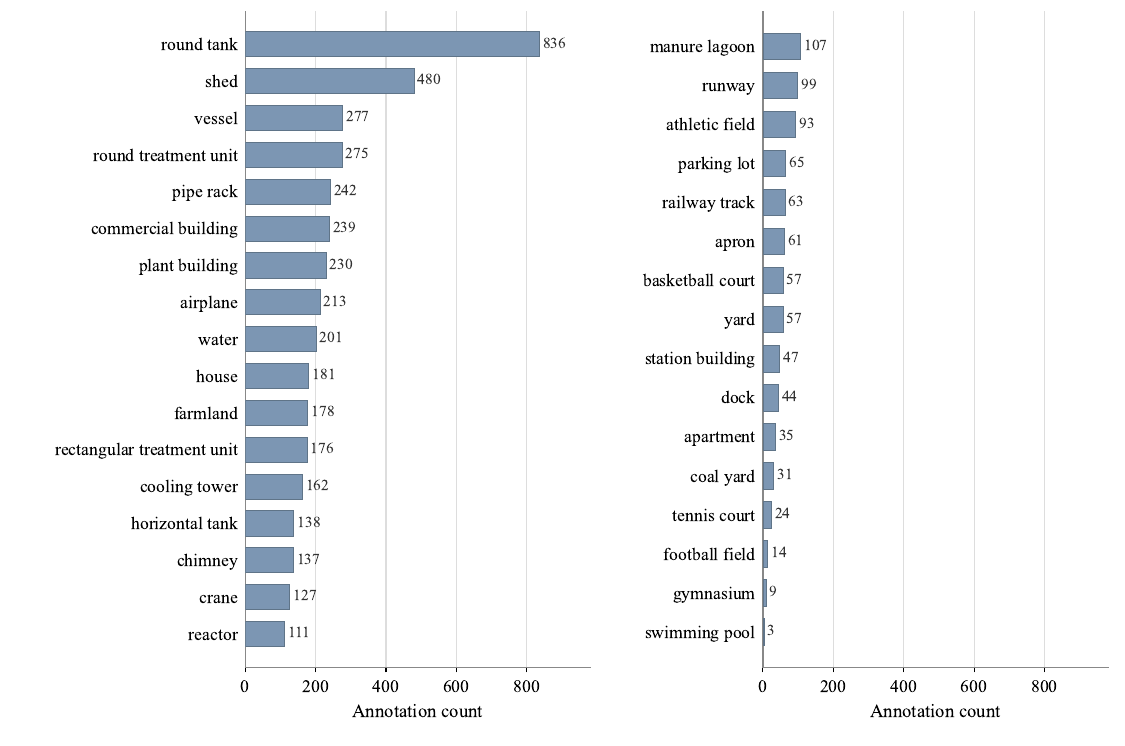}
\caption{Frequency distribution of the 33 diagnostic
element categories (5,012 annotations) in the
in-domain positive set.}
\label{fig:frequency_distribution}
\end{figure}

The 1,078 in-domain positive images are annotated with 5,012 diagnostic elements spanning 33 categories.
Table~\ref{tab:element_types} lists the diagnostic elements
and their annotation counts by land-use category.
Figure~\ref{fig:frequency_distribution} shows the frequency
distribution of individual element categories.
\begin{table}[t]
\centering
\footnotesize
\setlength{\tabcolsep}{3pt}
\begin{tabularx}{\columnwidth}{@{}>{\raggedright\arraybackslash}p{0.30\columnwidth} >{\raggedright\arraybackslash}Xr@{}}
\toprule
\textbf{Category} &
\textbf{Diagnostic element types} &
\textbf{Count} \\
\midrule
Airport
& runway, apron, airplane
& 373 \\
Concentrated Animal Feeding Operation
& shed, manure lagoon, farmland
& 678 \\
Commercial Area
& commercial building, apartment, parking lot
& 304 \\
Nuclear Power Plant
& reactor, cooling tower, plant building, water
& 281 \\
Port
& vessel, crane, dock, yard, water
& 591 \\
Processing Plant
& pipe rack, horizontal tank
& 380 \\
Railway Station
& railway track, station building, parking lot
& 145 \\
Refinery and Terminal
& round tank
& 836 \\
Rural Residential
& house, farmland
& 268 \\
Stadium
& athletic field, basketball court, tennis court,
football field, gymnasium, swimming pool
& 200 \\
Thermal Power Plant
& plant building, chimney, cooling tower, coal yard
& 440 \\
Wastewater Treatment Plant
& round treatment unit, rectangular treatment unit, water
& 516 \\
\midrule
\textbf{Total}
& \textbf{33 unique element types}
& \textbf{5,012} \\
\bottomrule
\end{tabularx}

\caption{Diagnostic element types and total element annotation counts for each land-use category in the in-domain positive set.}
\label{tab:element_types}
\end{table}

\section{Annotation and Benchmark Protocols}
\label{sec:appendix_annotation_protocols}

\subsection{Evidence-Grounded Reasoning Annotations}
\label{sec:appendix_gpt_prompt}

\begin{figure*}[!tp]
\centering
\includegraphics[width=\textwidth,height=0.90\textheight,keepaspectratio]{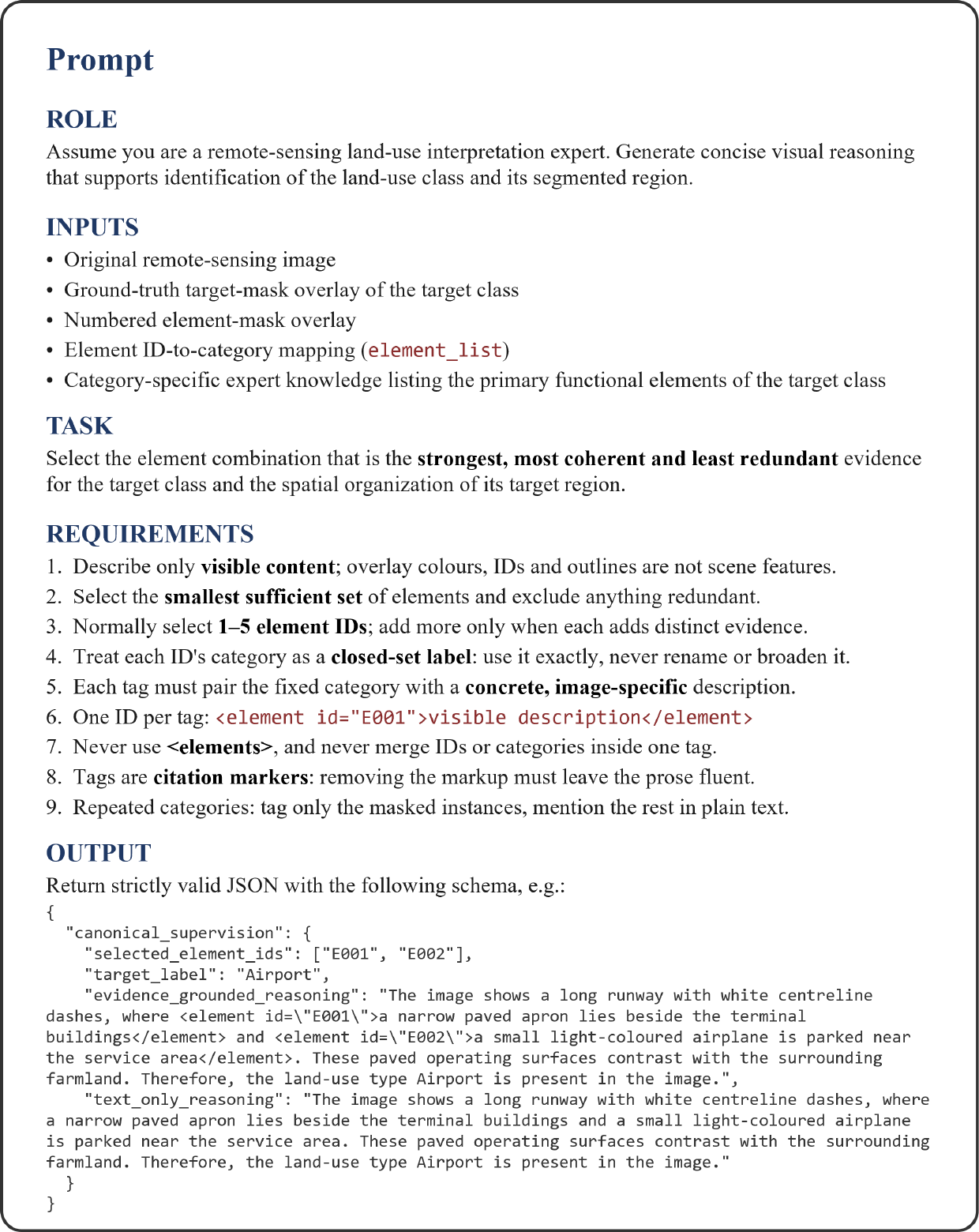}
\caption{Prompt template for generating evidence-grounded reasoning annotations with GPT-5.5.}
\label{fig:gpt_prompt}
\end{figure*}

GPT-5.5 generates reasoning annotations from the original image, target category, region annotation, numbered element masks, element ID-to-category mapping, and category-specific expert knowledge. The generated descriptions identify diagnostic elements and explain their spatial relationships to the target functional region. Figure~\ref{fig:gpt_prompt} presents the annotation prompt.

\subsection{Representative Annotation Examples}
\begin{figure*}[!tp]
\centering
\includegraphics[width=\textwidth,keepaspectratio]{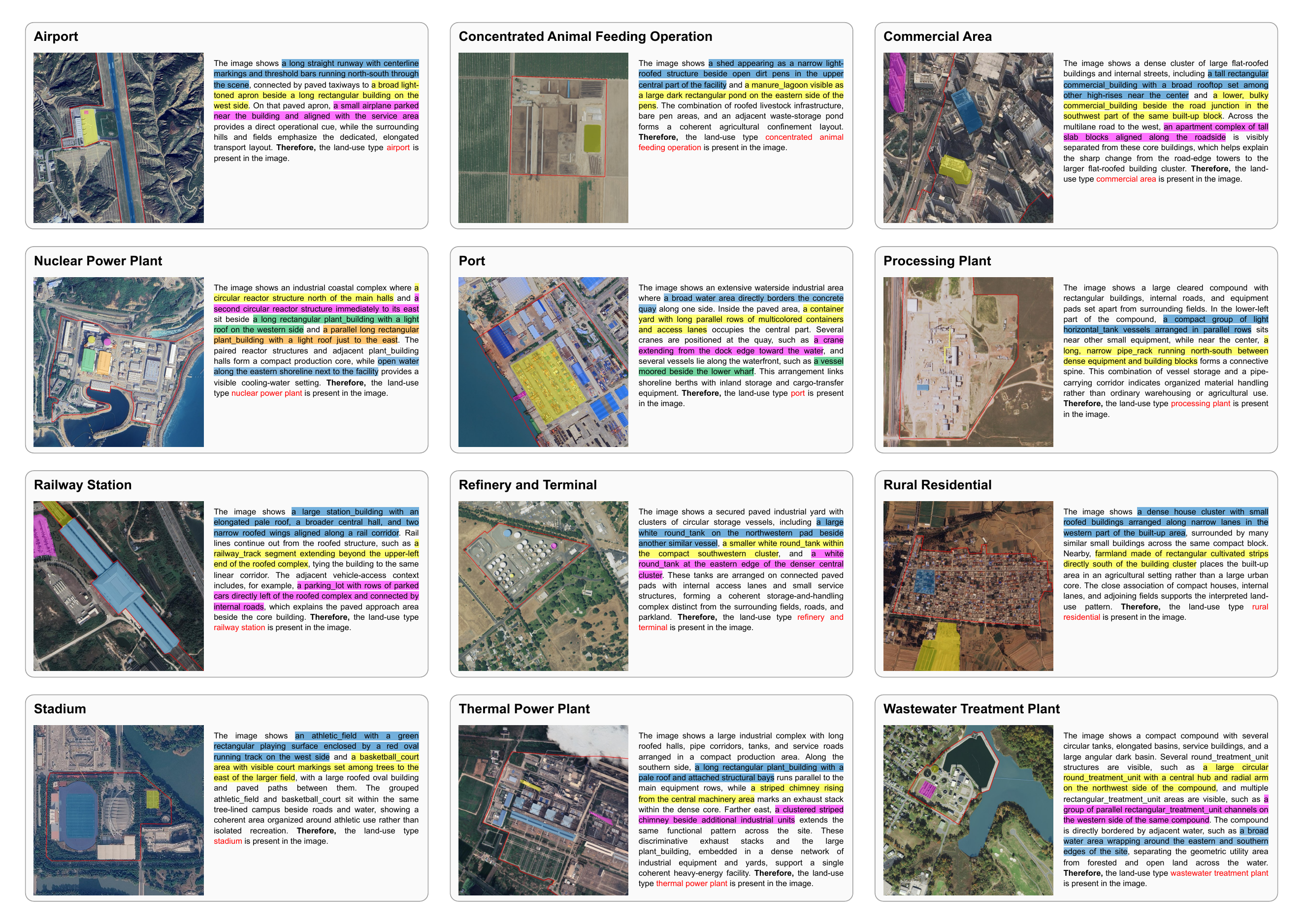}
\caption{Representative annotation examples for the 12 foreground land-use categories. Functional regions are outlined in red, diagnostic elements are shown as colored masks, and corresponding reasoning descriptions are provided.}
\label{fig:category_cards}
\end{figure*}

Figure~\ref{fig:category_cards} presents representative annotations for the 12 foreground land-use categories.

\subsection{Benchmark Task Protocols}
\label{sec:appendix_prompt_template}

Table~\ref{tab:supp_task_protocols} summarizes the input and output formats of the six benchmark protocols, together with the region-mask label assignment mechanism and the additional evidence-grounded reasoning setting. Representative instructions and output examples are provided below.

\medskip
\begin{table*}[t]
\centering
\small
\renewcommand{\arraystretch}{1.16}
\setlength{\tabcolsep}{4pt}
\begin{tabularx}{\textwidth}{
@{}
>{\raggedright\arraybackslash}p{0.25\textwidth}
>{\raggedright\arraybackslash}p{0.17\textwidth}
>{\raggedright\arraybackslash}p{0.30\textwidth}
>{\raggedright\arraybackslash}X
@{}}
\toprule
\textbf{Protocol} &
\textbf{Input} &
\textbf{Output} &
\textbf{Region-mask label assignment} \\
\midrule
Visual-only segmentation
& Image
& 13-class land-use semantic map
& Direct semantic prediction \\
Multi-task segmentation
& Image
& 13-class land-use semantic map +
binary element mask
& Direct semantic prediction \\
Category-conditioned semantic segmentation
& Image + Instruction
& 13-class land-use semantic map
& Direct semantic prediction \\
Referring-style segmentation
& Image + Instruction
& Category text + region mask
& From generated category text \\
Reasoning segmentation
& Image + Instruction
& Reasoning text + region mask
& From generated category text \\
Evidence-assisted referring segmentation (Ours)
& Image + Instruction
& 13-class land-use semantic map +
34-class element semantic map
& Direct semantic prediction \\
\midrule
\multicolumn{4}{@{}l}{\emph{Additional setting}} \\
Evidence-grounded reasoning
& Image + Instruction
& Evidence-grounded text + element masks +
region mask
& From generated category text \\
\bottomrule
\end{tabularx}

\caption{Input and output formats of the six benchmark protocols and the additional evidence-grounded reasoning setting. “Direct semantic prediction” denotes protocols that directly predict class-specific semantic maps, whereas “From generated category text” denotes protocols in which the semantic label of each predicted functional-region mask is determined by the corresponding generated category text.}
\label{tab:supp_task_protocols}
\end{table*}

\noindent\textbf{Category List.}

The category list contains the following 12 foreground land-use categories: airport,
concentrated animal feeding operation, commercial area, nuclear power plant, port,
processing plant, railway station, refinery and terminal, rural residential, stadium,
thermal power plant, and wastewater treatment plant.
In the following prompts, \texttt{\{Category List\}} denotes this list.

\medskip
\noindent\textbf{Semantic Segmentation and Multi-Task Learning.}

Visual-only segmentation predicts a 13-class land-use semantic map from the input image.
Multi-task segmentation additionally predicts a binary element mask, whose foreground is
the union of the selected annotated element masks. Negative samples yield all-background
outputs in both protocols.

\medskip
\noindent\textbf{Category-Conditioned Semantic Segmentation.}

\noindent\emph{Prompt.}
\begin{quote}
Please perform semantic segmentation of this remote sensing image using the following
13 categories: background, \texttt{\{Category List\}}.
Segment all regions belonging to each category.
Background consists of all regions that do not belong to any of the 12 target
land-use categories.
\end{quote}

\noindent\emph{Positive answer.}\\
A 13-class semantic map containing the identified functional region.

\noindent\emph{Negative answer.}\\
An all-background semantic map.

\medskip
\noindent\textbf{Referring-style Segmentation.}

\noindent\emph{Prompt.}
\begin{quote}
Please segment all \texttt{\{Category List\}} regions in this remote sensing image.
For each detected category, output the exact category name enclosed in
\texttt{\detokenize{<final>...</final>}}, followed immediately by the required segmentation token
group for its complete land-use region. Output one result per detected category,
ordered by the category list above.
Do not provide explanations or evidence annotations.
If none of the target categories is present, output exactly
\texttt{\detokenize{<final>No target land-use category is present in the image.</final>}}
and do not output any segmentation token.
\end{quote}

\noindent\emph{Positive answer.}\\
\texttt{\detokenize{<final>}commercial area\detokenize{</final>}[SEG]}\\
The generated category name determines the semantic label
assigned to the predicted region mask.

\noindent\emph{Negative answer.}\\
\texttt{\detokenize{<final>No target land-use category is present in the image.</final>}}

\medskip
\noindent\textbf{Reasoning Segmentation.}

\noindent\emph{Prompt.}
\begin{quote}
Please segment all \texttt{\{Category List\}} regions in this remote sensing image
and explain why.
For each detected category, describe the visible evidence supporting its
identification. Begin the explanation with ``The image shows''.
End that category's explanation with exactly
\texttt{\detokenize{<final>}Therefore, the land-use category \{category\} is present in the
image.\detokenize{</final>}}, replacing \texttt{\{category\}} with the exact category name.
Place the required segmentation token group immediately after
\texttt{\detokenize{</final>}} to segment the complete land-use region.
Do not use \texttt{\detokenize{<evidence>}} tags or segmentation tokens within the explanation.
Output category blocks in the order of the category list above.
If none of the target categories is present, output exactly
\texttt{\detokenize{<final>No target land-use category is present in the image.</final>}}
and do not output any segmentation token.
\end{quote}

\noindent\emph{Positive answer.}\\
\texttt{The image shows a large building and an adjacent parking lot.
\detokenize{<final>}Therefore, the land-use category commercial area is present
in the image.\detokenize{</final>}[SEG]}\\
The generated category name determines the semantic label
assigned to the predicted region mask.

\noindent\emph{Negative answer.}\\
\texttt{\detokenize{<final>No target land-use category is present in the image.</final>}}

\medskip
\noindent\textbf{Evidence-Assisted Referring Segmentation (Ours).}

\noindent\emph{Prompt.}
\begin{quote}
Please perform semantic segmentation of this remote-sensing image using the following
13 categories: background, \texttt{\{Category List\}}.
Segment all regions belonging to each category.
Background consists of all regions that do not belong to any of the 12 target
land-use categories.
\end{quote}

\noindent\emph{Output.}\\
The model jointly predicts a 13-class land-use semantic map and a 34-class element
semantic map without generating reasoning text.

\medskip
\noindent\textbf{Additional: Evidence-Grounded Reasoning.}

\noindent\emph{Prompt.}
\begin{quote}
Please segment all \texttt{\{Category List\}} regions in this remote sensing image
and explain why.
For each detected category, describe the visible evidence supporting its
identification. Begin the explanation with ``The image shows''.
Enclose each visible evidence phrase in
\texttt{\detokenize{<evidence>...</evidence>}} and place the required segmentation token
group immediately after \texttt{\detokenize{</evidence>}} to segment that evidence region.
Keep the surrounding explanatory text.
End that category's explanation with exactly
\texttt{\detokenize{<final>}Therefore, the land-use category \{category\} is present in the
image.\detokenize{</final>}}, replacing \texttt{\{category\}} with the exact category name.
Place the required segmentation token group immediately after
\texttt{\detokenize{</final>}} to segment the complete land-use region.
Output category blocks in the order of the category list above.
If none of the target categories is present, output exactly
\texttt{\detokenize{<final>No target land-use category is present in the image.</final>}}
and do not output any segmentation token.
\end{quote}

\noindent\emph{Positive answer.}\\
\texttt{The image shows
\detokenize{<evidence>}a large building\detokenize{</evidence>}[SEG] and
\detokenize{<evidence>}an adjacent parking lot\detokenize{</evidence>}[SEG].
\detokenize{<final>}Therefore, the land-use category commercial area is present
in the image.\detokenize{</final>}[SEG]}\\
The generated category name determines the semantic label
assigned to the predicted region mask.

\noindent\emph{Negative answer.}\\
\texttt{\detokenize{<final>No target land-use category is present in the image.</final>}}

\subsection{Oracle-Guided Evaluation}
\label{sec:appendix_oracle_protocol}

Oracle guidance is applied to the trained evidence-grounded reasoning models without additional training. For positive samples, only the annotated textual reasoning prefix is supplied at inference, ending with \texttt{\detokenize{<final>Therefore,}}. The model generates the remaining conclusion and the final segmentation prediction. For example, the supplied prefix is:

\begin{quote}
\small\ttfamily
The image shows
\detokenize{<evidence>}a large building\detokenize{</evidence>}[SEG] and an adjacent
\detokenize{<evidence>}parking lot\detokenize{</evidence>}[SEG].
\detokenize{<final>}Therefore,
\end{quote}


For negative samples, no oracle prefix is provided and the autonomous predictions are retained. Since annotated reasoning prefixes are available only for in-domain positive
samples, oracle results are reported on the in-domain test set (Table~\ref{tab:oracle_comparison}).

\section{Implementation Details}
\label{sec:appendix_model_training}

\subsection{Evidence-Assisted Referring Segmentation Architecture}
\label{sec:appendix_architecture}

\begin{figure*}[!tp]
\centering
\includegraphics[
    width=\textwidth,
    height=0.66\textheight,
    keepaspectratio
]{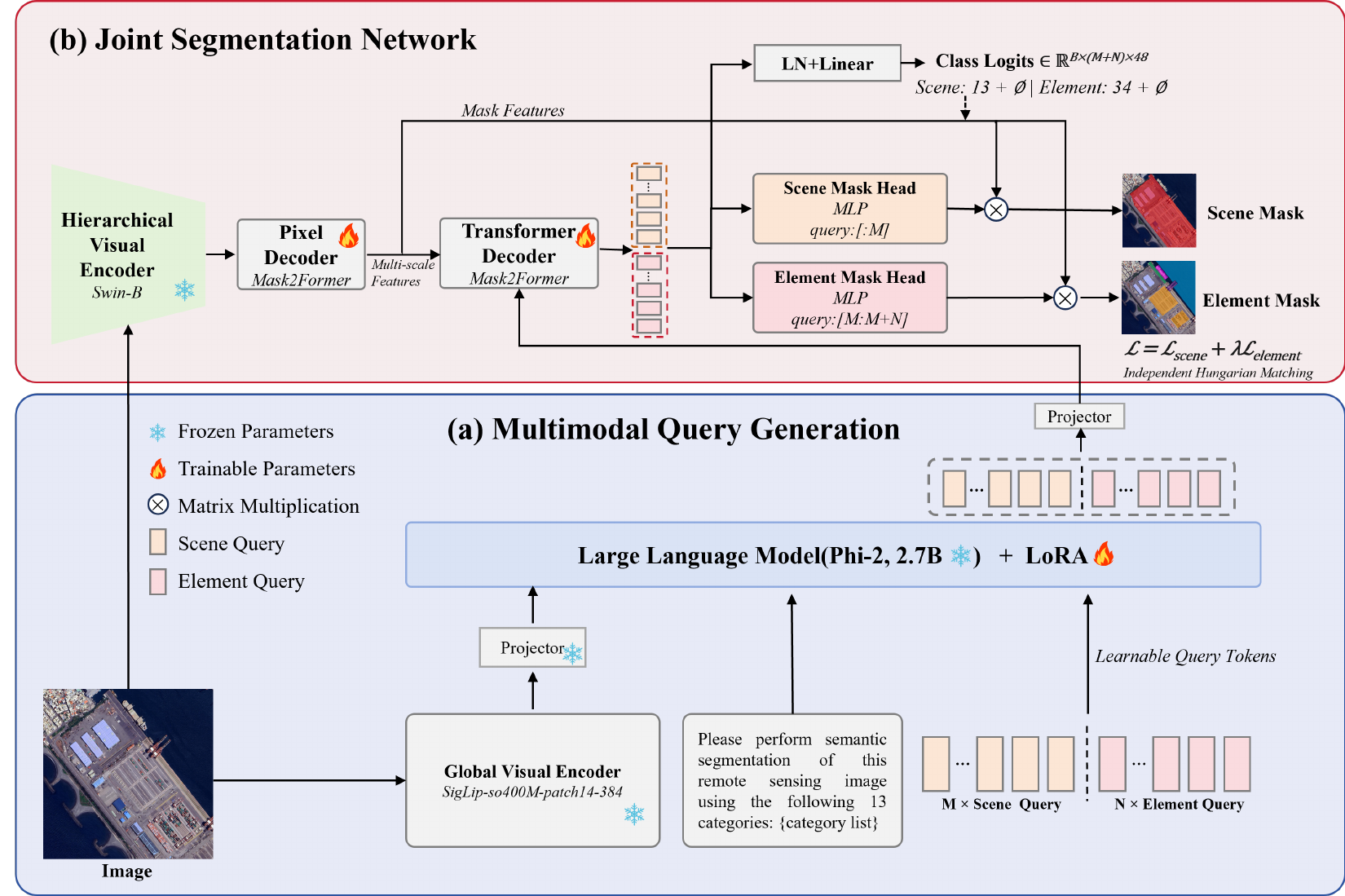}
\caption{Architecture of our evidence-assisted referring
segmentation model. (a) Multimodal query generation.
(b) Evidence-assisted segmentation for functional land-use
regions and diagnostic elements.}
\label{fig:appendix_architecture}
\end{figure*}

As illustrated in Figure~\ref{fig:appendix_architecture}, our evidence-assisted referring segmentation model follows the Mipha-3B multimodal architecture, using SigLIP as the visual encoder and Phi-2 as the language backbone. The model combines multimodal semantic modeling with dense spatial prediction through instruction-conditioned queries. The input image is processed by both a multimodal branch and a segmentation branch, while the textual instruction is incorporated through the multimodal branch.

In the multimodal branch, SigLIP encodes the image and a visual projector maps the resulting features into the language-model embedding space. The projected visual tokens, textual instruction, and learnable query tokens are jointly processed by Phi-2. The contextualized query representations are then projected into the segmentation-decoder space and used as content queries. In parallel, a Swin-B encoder and pixel decoder extract hierarchical multiscale visual features and high-resolution mask features. The queries are divided into functional land-use and diagnostic-element groups, both of which are processed by the same Transformer decoder over the shared multiscale visual features.

The decoded queries are passed through a shared classification projection and separate mask-embedding MLPs. Scene queries use the 13 land-use logits together with the shared no-object logit, whereas element queries use the 33 diagnostic-element logits and the element-background logit together with the same shared no-object logit. The corresponding mask embeddings are combined with the shared mask features to produce query-level masks, and the two query groups are matched independently to their respective targets using Hungarian matching.

\subsection{Training and Baseline Configuration}
\label{sec:appendix_training_configuration}

For our evidence-assisted referring segmentation model,
the multimodal backbone and segmentation encoder are
frozen during training, while LoRA adapters are applied
to the language model. The pixel decoder, Transformer
decoder, learnable queries and query projector, shared
classification projection, and task-specific mask-embedding
MLPs are optimized jointly. The functional land-use and
diagnostic-element groups use independent matching
objectives, with classification, binary cross-entropy,
and Dice losses applied under deep supervision.
No language-generation loss is used. The overall objective is

\begin{equation}
\mathcal{L}
=
\mathcal{L}_{\mathrm{scene}}
+
\lambda\mathcal{L}_{\mathrm{element}},
\end{equation}

where $\lambda$ controls the contribution of diagnostic-
element supervision. The main implementation settings are
summarized in Table~\ref{tab:main_hparams}.

\begin{table}[t]
\centering
\small
\begin{tabular}{@{}ll@{}}
\toprule
\textbf{Parameter} & \textbf{Value} \\
\midrule
Optimizer & AdamW \\
Learning rate & $1\times10^{-4}$ \\
LR scheduler & Cosine decay \\
Warm-up ratio & 0.03 \\
LoRA rank / alpha & 8 / 16 \\
LoRA target modules & $q/v$ projections \\
Precision & bf16 \\
Weight decay & 0.0 \\
Scene / element queries & 50 / 50 \\
Element loss weight $\lambda$ & 0.5 \\
Multimodal image size & $384\times384$ \\
Segmentation image size & $1024\times1024$ \\
\bottomrule
\end{tabular}
\caption{Training configuration of our evidence-assisted
referring segmentation model.}
\label{tab:main_hparams}
\end{table}

For the comparison methods, Mask2Former, VMamba,
DeepLabV3, YOLOP, and YOLOPv3 are trained from random
initialization, whereas the LLM-based baselines are
initialized from their corresponding official released
checkpoints. All baseline models use an input resolution of
$1024\times1024$, a total of 20,000 training steps,
evaluation every 2,000 steps, and a global batch size of 8.
Task-specific output interfaces are adapted where necessary
to match the corresponding ComplexLU protocols.

\paragraph{Pretrained-weight comparison.}
For visual semantic segmentation, we additionally examine
the effect of pretrained initialization under task-compatible
settings. Mask2Former, VMamba, and DeepLabV3 are fine-tuned
directly from their respective released checkpoints.

For multi-task learning, the released YOLOP and YOLOPv3 checkpoints are not directly used because their pretraining tasks and output spaces differ substantially from the ComplexLU multi-task setting. Instead, we construct a Mask2Former-based multi-task variant following the same scene--element prediction structure as our model: decoder queries are divided into scene and element groups, with separate mask-prediction heads for functional land-use and diagnostic-element segmentation. This variant is initialized from the released Mask2Former checkpoint and fine-tuned under the same ComplexLU training protocol. Table~\ref{tab:pretrained_baselines} reports the resulting
pretrained visual semantic segmentation baselines and the
Mask2Former-based multi-task baseline together with our model.

\begin{table*}[t]
\centering
\small
\begin{tabular}{@{}llrrrrrr@{}}
\toprule
& & \multicolumn{3}{c}{In-domain}
& \multicolumn{3}{c}{Out-of-domain} \\
\cmidrule(lr){3-5}\cmidrule(lr){6-8}
Method & Initialization
& mIoU & mAcc & OA
& mIoU & mAcc & OA \\
\midrule

\multicolumn{8}{@{}l}{\textit{Visual-Only Segmentation}} \\

Mask2Former
& released
& 73.89 & 85.17 & 97.52
& 36.88 & 44.65 & 82.31 \\

VMamba
& released
& 74.87 & 86.43 & 97.49
& 40.67 & 47.91 & 83.02 \\

DeepLabV3
& released
& 67.84 & 76.10 & 96.77
& 30.09 & 35.62 & 80.74 \\

\midrule

\multicolumn{8}{@{}l}{\textit{Multi-Task Segmentation}} \\

Mask2Former-based variant 
& released
& 74.32 & \textbf{87.02} & 97.50
& 42.58 & 50.56 & 84.13 \\
\midrule
\textbf{Ours}
& Mipha-3B + Swin-B
& \textbf{76.08} & 86.19 & \textbf{97.60}
& \textbf{53.75} & \textbf{63.04} & \textbf{86.78} \\
\bottomrule
\end{tabular}

\caption{Pretrained-weight comparison on ComplexLU. The visual-only baselines are Mask2Former, VMamba, and DeepLabV3 fine-tuned from their respective released checkpoints. The multi-task baseline is a Mask2Former-based variant following the same scene--element prediction structure as our model; it is initialized from the released Mask2Former checkpoint and trained with element supervision, i.e.\ the same element labels used by our model.}
\label{tab:pretrained_baselines}
\end{table*}

Task-compatible pretrained initialization substantially improves the in-domain performance of the visual semantic segmentation baselines, while their out-of-domain performance remains notably lower. The Mask2Former-based multi-task variant further improves out-of-domain mIoU over the strongest pretrained visual-only baseline, but still remains below our model. Overall, these results indicate that pretrained visual representations and element-aware multi-task learning are beneficial, but are insufficient to fully address cross-region generalization.

\section{Additional Benchmark Results}

\label{sec:appendix_additional_benchmark}

\subsection{Category-Wise Performance}

Table~\ref{tab:per_class} reports the per-category IoU and
pixel accuracy of Ours w/ evidence on the in-domain
and out-of-domain test sets. The final two rows report the average over all
13 classes and the average over the 12 positive categories (marked with $^{*}$),
respectively.

\begin{table*}[t]
\centering
\small
\begin{tabular}{@{}lrrrr@{}}
\toprule
\multirow{2}{*}{\textbf{Category}}
& \multicolumn{2}{c}{\textbf{In-domain}}
& \multicolumn{2}{c}{\textbf{Out-of-domain}} \\
\cmidrule(lr){2-3}\cmidrule(lr){4-5}
& IoU & Acc & IoU & Acc \\
\midrule
Background
& 0.9751 & 0.9854 & 0.8599 & 0.9535 \\
Airport
& 0.8690 & 0.9170 & 0.6124 & 0.6416 \\
Concentrated Animal Feeding Operation
& 0.8382 & 0.9041 & 0.4111 & 0.4370 \\
Commercial Area
& 0.5751 & 0.8457 & 0.0838 & 0.1970 \\
Nuclear Power Plant
& 0.7928 & 0.8606 & 0.5142 & 0.5625 \\
Port
& 0.7519 & 0.8954 & 0.5956 & 0.7631 \\
Processing Plant
& 0.7341 & 0.8698 & 0.6558 & 0.8306 \\
Railway Station
& 0.4879 & 0.6224 & 0.4744 & 0.5660 \\
Refinery and Terminal
& 0.8062 & 0.8719 & 0.6756 & 0.6856 \\
Rural Residential
& 0.8990 & 0.9515 & 0.3580 & 0.5836 \\
Stadium
& 0.7256 & 0.8126 & 0.6270 & 0.6635 \\
Thermal Power Plant
& 0.7984 & 0.9379 & 0.4026 & 0.5779 \\
Wastewater Treatment Plant
& 0.6375 & 0.7311 & 0.7171 & 0.7339 \\
\midrule

\textbf{mIoU / mAcc}
& \textbf{0.7608} & \textbf{0.8619}
& \textbf{0.5375} & \textbf{0.6304} \\

\textbf{mIoU$^{*}$ / mAcc$^{*}$}
& 0.7430 & 0.8517
& 0.5106 & 0.6035 \\
\bottomrule
\end{tabular}
\caption{Per-category IoU and accuracy of our model on the in-domain and
out-of-domain test sets. The first summary row averages all 13 classes listed above,
including background; the starred row averages only the 12 positive land-use categories.}
\label{tab:per_class}
\end{table*}

Performance varies substantially across land-use categories.
Rural Residential and Commercial Area exhibit the largest
cross-region degradation, followed by CAFO and Thermal Power
Plant, indicating greater sensitivity to geographic
distribution shift. Commercial Area and Railway Station are
also among the most challenging categories in-domain. In
contrast, categories such as Processing Plant, Refinery and
Terminal, and Stadium show comparatively stable performance
across regions. The unstarred average is higher mainly because it includes the
background class, which is far easier to segment than any functional category.

\subsection{Negative-Sample Rejection}
\label{sec:appendix_negative}

Table~\ref{tab:negative_rejection} evaluates the ability to
reject images containing none of the target land-use
categories. FP denotes negative images receiving a foreground
prediction, while FR denotes positive images without a valid
foreground prediction.

\begin{table}[t]
\centering
\small
\setlength{\tabcolsep}{3.5pt}
\begin{tabular}{@{}lrrrrrr@{}}
\toprule
\textbf{Test set}
& \textbf{Pos.}
& \textbf{Neg.}
& \textbf{FP}
& \textbf{FR}
& \textbf{Prec.}
& \textbf{Rec.} \\
\midrule
In-domain
& 324 & 850 & 7 & 6 & 0.9929 & 0.9918 \\
Out-of-domain
& 902 & 406 & 50 & 106 & 0.7706 & 0.8768 \\
\bottomrule
\end{tabular}
\caption{Negative-sample rejection performance on the
in-domain and out-of-domain test sets.}
\label{tab:negative_rejection}
\end{table}

Negative-sample rejection remains reliable in-domain but
degrades under out-of-domain evaluation, as reflected by the
lower negative-class precision and recall. This shows that
cross-region distribution shift affects not only spatial
delineation but also the recognition of whether a target
functional land-use category is present.

\subsection{Qualitative Comparison Across Model Families}
\label{sec:appendix_qualitative}

\begin{figure*}[p]
\centering
\includegraphics[
    height=0.89\textheight,
    keepaspectratio
]{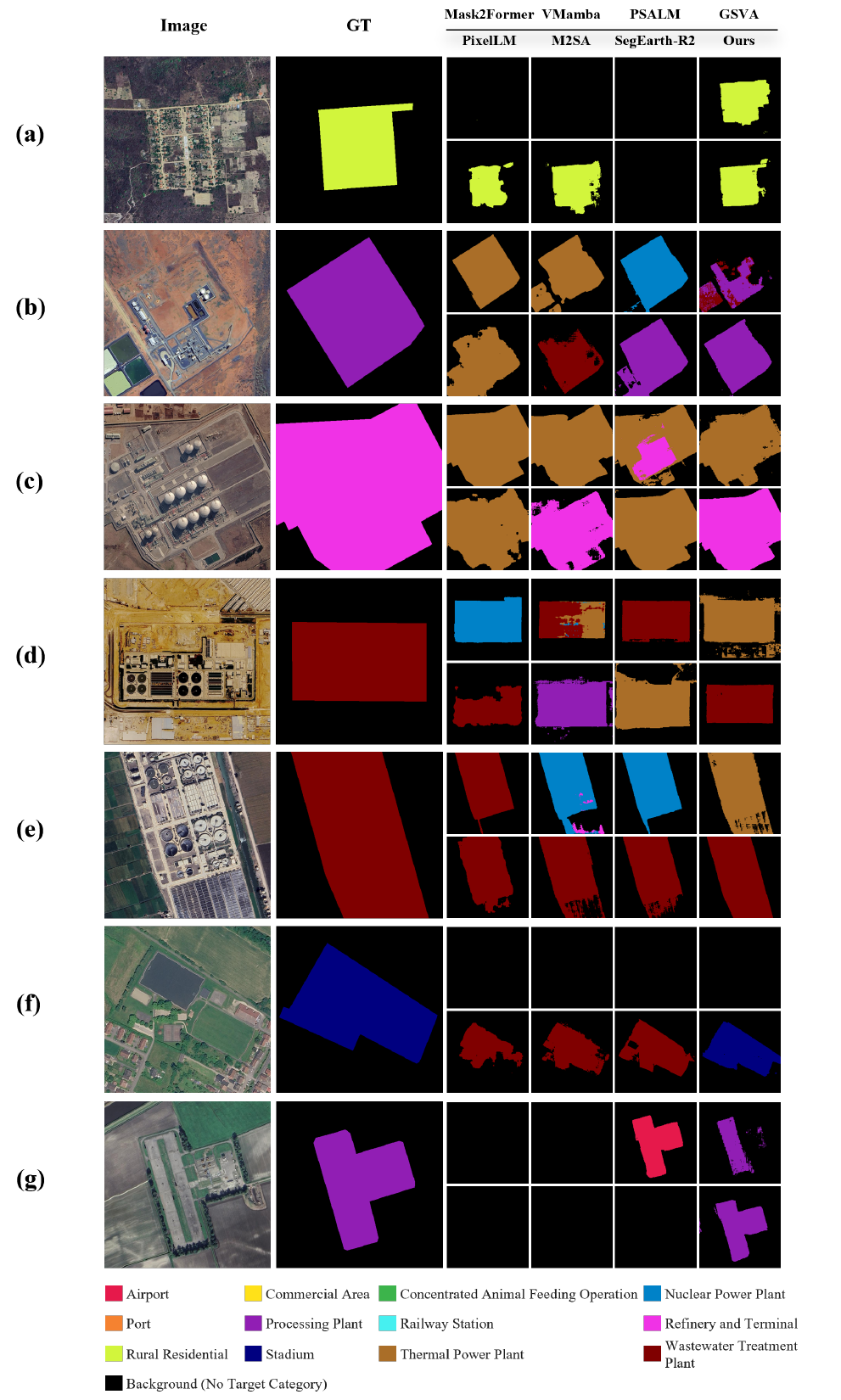}
\caption{Qualitative semantic segmentation results on positive samples (a)--(g). From top to bottom, the target categories are rural residential, processing plant, refinery and terminal, wastewater treatment plant, wastewater treatment plant, stadium, and processing plant. Columns show the input image, the ground-truth semantic map, and the semantic segmentation predictions of the compared models. Colours denote the 12 foreground land-use categories according to the legend at the bottom of the panel.}
\label{fig:appendix_qual_pos}
\end{figure*}

\begin{figure*}[p]
\centering
\includegraphics[
    height=0.89\textheight,
    keepaspectratio
]{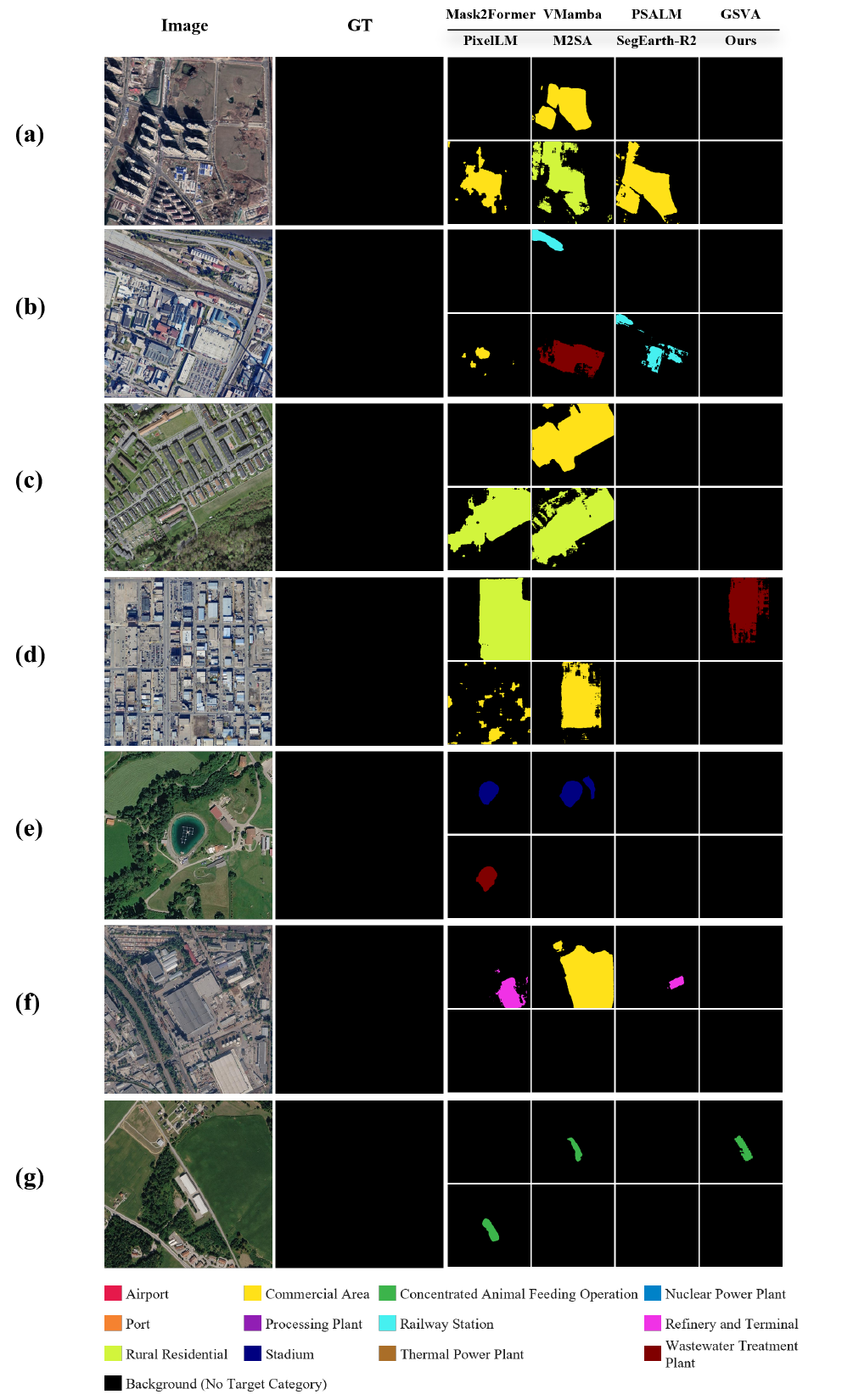}
\caption{Qualitative semantic segmentation results on hard negative samples (a)--(g), in which none of the 12 target land-use categories is present. Columns show the input image, the ground-truth semantic map, and the semantic segmentation predictions of the compared models. Colours denote the 12 foreground land-use categories according to the legend at the bottom of the panel; because the correct output is an all-background map, any coloured region represents a false positive.}
\label{fig:appendix_qual_neg}
\end{figure*}

Figures~\ref{fig:appendix_qual_pos} and~\ref{fig:appendix_qual_neg} present qualitative
segmentation results on positive and hard negative samples, respectively.

\renewcommand{\dblfloatpagefraction}{0.8}

\subsection{Few-Shot Comparison and Data Efficiency}
\label{sec:appendix_few_shot}

We further evaluate performance under limited supervision.
For each $k$-shot setting, we sample $k$ positive images per
foreground category and retain approximately the same
positive-to-negative ratio as the full training set. All
models are evaluated on the same in-domain and out-of-domain
test sets.

We additionally evaluate a class-embedding variant of our evidence-assisted model. The default formulation used in the main experiments, denoted as Ours (linear) in Table~\ref{tab:few_shot_comparison}, corresponds to Ours w/ evidence and uses a learned linear classifier. The class-embedding variant, denoted as Ours (class-embed), follows the PSALM-style formulation~\cite{zhang2024psalm} and replaces the learned linear classifier with query--class matching based on text embeddings of the functional land-use and diagnostic-element category names, while keeping the remaining model configuration unchanged.

Table~\ref{tab:few_shot_comparison} compares different models
under the same training budget.
\begin{table*}[t]
\centering
\small
\begin{tabular}{@{}llrrrrrr@{}}
\toprule
& & \multicolumn{3}{c}{In-domain}
& \multicolumn{3}{c}{Out-of-domain} \\
\cmidrule(lr){3-5}\cmidrule(lr){6-8}
Method & Protocol
& mIoU & mAcc & OA
& mIoU & mAcc & OA \\
\midrule

\multicolumn{8}{@{}l}{\textit{10-shot (436 training images)}} \\

Mask2Former
& Visual-only
& 58.38 & 69.50 & 95.81
& 25.52 & 31.25 & 77.48 \\

VMamba
& Visual-only
& 58.75 & 70.47 & 95.89
& 22.67 & 28.88 & 77.14 \\

PSALM
& Category-conditioned
& 53.07 & 62.21 & 95.56
& 27.80 & 35.10 & 79.54 \\

PixelLM
& Referring-style
& 63.89 & 77.50 & 96.12
& \textbf{48.80} & 58.41 & \textbf{85.57} \\

SegEarth-R2
& Referring-style
& 61.89 & 76.15 & 96.09
& 48.56 & \textbf{60.46} & 84.60 \\

Ours (linear)
& Evidence-assisted
& 60.82 & 70.74 & \textbf{96.28}
& 34.27 & 40.98 & 81.01 \\

Ours (class-embed)
& Evidence-assisted
& \textbf{65.05} & \textbf{78.98} & 96.25
& 45.20 & 55.48 & 83.99 \\

\midrule

\multicolumn{8}{@{}l}{\textit{Full data (2,738 training images)}} \\

PSALM
& Category-conditioned
& 71.83 & 82.50 & 97.34
& 40.13 & 48.83 & 83.24 \\

PixelLM
& Referring-style
& 70.68 & 80.41 & 97.10
& 51.07 & 58.71 & 86.54 \\

SegEarth-R2
& Referring-style
& 69.63 & 82.59 & 96.88
& 52.55 & \textbf{65.75} & 85.71 \\

Ours (linear)
& Evidence-assisted
& \textbf{76.08} & \textbf{86.19} & \textbf{97.60}
& 53.75 & 63.04 & 86.78 \\

Ours (class-embed)
& Evidence-assisted
& 73.04 & 83.47 & 97.44
& \textbf{56.41} & 64.45 & \textbf{88.49} \\

\bottomrule
\end{tabular}
\caption{Comparison under 10-shot training and the full-data setting. The 10-shot block includes visual-only baselines, LLM-based baselines, and two classification variants of our evidence-assisted model, whereas the full-data block reports the LLM-based models and both variants of our method. Mask2Former and VMamba in the 10-shot block are fine-tuned from their released pretrained checkpoints. Bold marks the best result in each column within each block.}
\label{tab:few_shot_comparison}
\end{table*}

Under the 10-shot setting, the LLM-based models consistently show stronger out-of-domain transfer than the visual-only baselines, with the referring-style models remaining particularly competitive. One possible reason is their explicit association between textual category semantics and predicted region masks: the generated category text determines the semantic label assigned to the corresponding mask, enabling pretrained multimodal representations to directly guide category-aware mask prediction. Together with the gains observed from our class-embedding variant under limited supervision, these results highlight the potential of explicitly incorporating language-based category semantics into mask classification to improve data efficiency and cross-region generalization.

We next examine the data efficiency of our model by comparing evidence-assisted training with its scene-only counterpart under different training budgets, as summarized in Table~\ref{tab:shot_ablation}.

\begin{table*}[t]
\centering
\footnotesize
\setlength{\tabcolsep}{4pt}
\begin{tabular*}{\textwidth}{@{}l@{\extracolsep{\fill}} ccc ccc ccc ccc@{}}
\toprule
& \multicolumn{6}{c}{In-domain}
& \multicolumn{6}{c}{Out-of-domain} \\
\cmidrule(lr){2-7}\cmidrule(lr){8-13}

& \multicolumn{3}{c}{Ours w/ evidence}
& \multicolumn{3}{c}{Ours w/o evidence}
& \multicolumn{3}{c}{Ours w/ evidence}
& \multicolumn{3}{c}{Ours w/o evidence} \\
\cmidrule(lr){2-4}
\cmidrule(lr){5-7}
\cmidrule(lr){8-10}
\cmidrule(lr){11-13}

Shots (images)
& mIoU & mAcc & OA
& mIoU & mAcc & OA
& mIoU & mAcc & OA
& mIoU & mAcc & OA \\
\midrule

2 (87)
& \textbf{43.12} & \textbf{53.13} & \textbf{94.06}
& 37.62 & 44.55 & 93.45
& \textbf{21.29} & \textbf{28.49} & 75.61
& 20.03 & 24.50 & \textbf{75.92} \\

10 (436)
& \textbf{60.82} & \textbf{70.74} & \textbf{96.28}
& 55.96 & 66.56 & 95.63
& \textbf{34.27} & \textbf{40.98} & \textbf{81.01}
& 28.06 & 34.30 & 78.55 \\

20 (872)
& \textbf{68.23} & \textbf{78.32} & \textbf{96.86}
& 62.76 & 74.41 & 96.33
& \textbf{42.01} & \textbf{49.88} & \textbf{83.38}
& 33.67 & 41.28 & 79.90 \\

40 (1,743)
& \textbf{74.56} & \textbf{84.00} & \textbf{97.51}
& 71.36 & 80.94 & 97.25
& \textbf{47.41} & \textbf{56.92} & \textbf{84.74}
& 43.91 & 52.09 & 84.27 \\

Full (2,738)
& \textbf{76.08} & \textbf{86.19} & \textbf{97.60}
& 71.06 & 83.26 & 97.19
& \textbf{53.75} & \textbf{63.04} & \textbf{86.78}
& 39.17 & 49.57 & 82.12 \\

\bottomrule
\end{tabular*}

\caption{Data efficiency of \textbf{Ours} w/ evidence and
\textbf{Ours} w/o evidence across different training budgets.
Bold indicates the better result within each paired setting.}
\label{tab:shot_ablation}
\end{table*}

For Ours w/ evidence, segmentation performance
improves steadily as the training budget increases, showing
that additional training samples consistently improve model
performance. Moreover, evidence-assisted training achieves
higher in-domain and out-of-domain mIoU than its scene-only
counterpart at every reported budget, showing that element
supervision provides stable gains under limited training
data. Notably, the 20-shot setting uses only 872 training
images, roughly one-third of the full 2,738-image training
set, yet already exceeds the out-of-domain mIoU of the
strongest pretrained visual-only baseline reported in
Table~\ref{tab:pretrained_baselines}. This further demonstrates
the substantial potential of evidence-assisted referring
segmentation under limited-data settings.

\section{Ablation Studies}
\label{sec:appendix_ablations}

\subsection{Effect of Element-Supervision Weight}
\label{sec:appendix_lambda}

Table~\ref{tab:lambda_ablation} reports the effect of the
element-supervision weight and classification-head formulation.
We vary the element-supervision weight $\lambda$ while
keeping the scene--element query allocation fixed. For the
linear-head configurations, $\lambda=0$ retains the element
branch but removes its supervision.

\begin{table*}[t]
\centering
\footnotesize
\setlength{\tabcolsep}{4.5pt}
\begin{tabular*}{\textwidth}{@{}l c@{\extracolsep{\fill}} rrr rrr@{}}
\toprule
\multirow{2}{*}{Head}
& \multirow{2}{*}{$\lambda$}
& \multicolumn{3}{c}{In-domain}
& \multicolumn{3}{c}{Out-of-domain} \\
\cmidrule(lr){3-5}\cmidrule(lr){6-8}
& & mIoU & mAcc & OA & mIoU & mAcc & OA \\
\midrule

linear
& 0.00
& 75.19 & \textbf{87.33} & 97.43
& 51.07 & 60.59 & 86.26 \\

linear
& 0.25
& 74.84 & 86.85 & 97.42
& 52.58 & 61.33 & 86.64 \\

linear
& 0.50$^{*}$
& \textbf{76.08} & 86.19 & \textbf{97.60}
& 53.75 & 63.04 & 86.78 \\

linear
& 0.75
& 76.06 & 87.03 & 97.52
& 51.24 & 62.07 & 85.68 \\

linear
& 1.00
& 75.08 & 84.57 & 97.59
& 51.45 & 60.09 & 86.39 \\

\midrule

class-emb
& 0.50
& 73.04 & 83.47 & 97.44
& \textbf{56.41} & \textbf{64.45} & \textbf{88.49} \\

\bottomrule
\end{tabular*}

\caption{Effect of the element-supervision weight and classification head on
segmentation performance. $^{*}$Selected configuration; bold marks the best value in
each metric column.}
\label{tab:lambda_ablation}
\end{table*}

Among the linear-head configurations, $\lambda=0.5$ achieves
the highest in-domain and out-of-domain mIoU. Compared with $\lambda=0$,
the improvement is more pronounced out-of-domain, indicating
a greater benefit from element supervision for cross-region
generalization.

\paragraph{Classification-head variant.}
We further compare the linear and class-embedding classification formulations. In the class-embedding variant, the semantic names of the functional land-use categories and diagnostic elements are encoded as text embeddings and used as class representations for query--class matching. The class-embedding formulation is particularly effective under limited supervision, improving both in-domain and out-of-domain performance in the 10-shot setting and achieving stronger out-of-domain generalization with full training data. These results further demonstrate the value of language-derived class representations for data-efficient learning and cross-region transfer.

\subsection{Scene--Element Query Allocation and Capacity}
\label{sec:appendix_query_allocation}

Table~\ref{tab:query_allocation} summarizes the effect of
scene--element query allocation and capacity. We vary the
numbers of scene queries $M$ and element queries $N$ used by
the shared decoder to jointly examine scene--element query
allocation and representation capacity.

\begin{table}[t]
\centering
\scriptsize
\setlength{\tabcolsep}{2.5pt}
\resizebox{\columnwidth}{!}{
\begin{tabular}{@{}ll rrr rrr@{}}
\toprule
& & \multicolumn{3}{c}{In-domain}
& \multicolumn{3}{c}{Out-of-domain} \\
\cmidrule(lr){3-5}\cmidrule(lr){6-8}
$M$ & $N$
& mIoU & mAcc & OA
& mIoU & mAcc & OA \\
\midrule

13 & 0
& 76.00 & 84.79 & 97.64
& 50.90 & 60.79 & 85.79 \\
13 & 34
& \textbf{76.85} & 85.89 & \textbf{97.71}
& 53.87 & 64.59 & 86.38 \\
13 & 50
& 76.38 & \textbf{87.52} & 97.57
& 51.64 & 63.00 & 85.69 \\

\midrule

25 & 0
& 74.72 & 84.95 & 97.59
& 49.72 & 58.90 & 85.61 \\
25 & 34
& 76.51 & 85.26 & 97.68
& 51.33 & 62.13 & 85.75 \\
25 & 50
& 76.40 & 86.50 & 97.63
& \textbf{54.85} & \textbf{65.68} & \textbf{87.09} \\

\midrule

50 & 0
& 74.88 & 85.73 & 97.45
& 49.95 & 59.61 & 85.60 \\
50 & 34
& 75.48 & 85.65 & 97.48
& 51.82 & 61.55 & 86.53 \\
50 & 50
& 76.08 & 86.19 & 97.60
& 53.75 & 63.04 & 86.78 \\

\midrule

75 & 0
& 74.62 & 84.79 & 97.53
& 47.20 & 56.78 & 84.47 \\

\midrule

100 & 0
& 71.06 & 83.26 & 97.19
& 39.17 & 49.57 & 82.12 \\

\bottomrule
\end{tabular}
}

\caption{Effect of scene ($M$) and element ($N$) query
allocation and capacity on segmentation performance.
Bold marks the best value in each metric column.}
\label{tab:query_allocation}
\end{table}

For each matched scene-query budget of $M=13$, $25$, and $50$, introducing supervised element queries improves out-of-domain mIoU relative to the corresponding scene-only configuration. The best-performing configurations do not correspond to the largest total query budget, highlighting the importance of how representation capacity is allocated between scene and element queries.

\end{document}